\pdfoutput=1
\documentclass[10pt,a4paper]{article}
\usepackage[T1]{fontenc}
\usepackage[hmargin=22.7mm,vmargin=25mm]{geometry}
\usepackage{indentfirst}
\usepackage{amsmath,amssymb,amsthm}
\usepackage{graphicx}
\usepackage{booktabs}
\usepackage[font={small,sf},labelfont=bf,tableposition=top]{caption}
\usepackage[numbers,sort&compress]{natbib}
\usepackage{algorithm}
\usepackage{algpseudocode}
\usepackage{placeins}
\usepackage[colorlinks=true,linkcolor=blue,citecolor=blue,urlcolor=blue]{hyperref}

\newtheorem{proposition}{Proposition}
\newtheorem{lemma}{Lemma}
\theoremstyle{definition}
\newtheorem{definition}{Definition}
\newtheorem{remark}{Remark}
\newtheorem{example}{Example}

\newcommand{\cX}{\mathcal{X}}
\newcommand{\cM}{\mathcal{M}}
\newcommand{\cD}{\mathcal{D}}
\newcommand{\cU}{\mathcal{U}}
\newcommand{\Bell}{\operatorname{Bell}}
\newcommand{\stirling}[2]{\genfrac{\{}{\}}{0pt}{}{#1}{#2}}
\newcommand{\pred}{\operatorname{pr}}
\DeclareMathOperator*{\argmax}{arg\,max}

\newenvironment{pflemsubadd}{\begin{proof}[Proof of Lemma~\ref{lem:subadd}]}{\end{proof}}
\newenvironment{pfproprep}{\begin{proof}[Proof of Proposition~\ref{prop:rep}]}{\end{proof}}
\newenvironment{pfproporder}{\begin{proof}[Proof of Proposition~\ref{prop:order}]}{\end{proof}}
\newenvironment{pflemlocal}{\begin{proof}[Proof of Lemma~\ref{lem:local}]}{\end{proof}}
\newenvironment{pfbound}{\begin{proof}[Proof of the bound \eqref{eq:bound}]}{\end{proof}}
\newenvironment{pfpropbinary}{\begin{proof}[Proof of Proposition~\ref{prop:binary}]}{\end{proof}}
\newenvironment{pfpropdp}{\begin{proof}[Proof of Proposition~\ref{prop:dp}]}{\end{proof}}

\title{Staged directed acyclic graphs for context-specific causal discovery in health data}
\author{Manuele Leonelli\thanks{ORCID: 0000-0002-2562-5192.}\\[0.6ex]
School of Science and Technology, IE University\\
Paseo de la Castellana 259E, 28046 Madrid, Spain\\
\texttt{manuele.leonelli@ie.edu}}
\date{}

\begin{document}
\maketitle

\begin{abstract}
A treatment or risk factor often matters for some patients only, a context-specific independence that Bayesian networks leave hidden in their probability tables and unused in learning. Staged trees make it explicit, but learning them requires searching variable orders and partitions of exponentially many vertices, so current algorithms stop at about ten variables. We show that a staged tree, whatever its order, is the same model as a directed acyclic graph whose vertices carry partitions of their parent configurations, called a staged DAG. Learning reduces to a best-partition problem for each candidate parent set, solved by branch and bound, and to the dynamic programme of exact Bayesian network learning. The Bayesian information criterion overfits because it penalizes the number of stages, not the search among the many partitions with that number. A uniform prior over parent sets and partitions corrects this. In simulations the learner matches or improves the exhaustive order search at a hundredth of its cost and, with the prior, predicts as well as a Bayesian network learner with a third fewer parameters. In the International Stroke Trial (18\,304 patients, sixteen variables) the prior leaves both randomized treatments without parents, whereas the criterion alone gives each four. The learned stages recover the excess bleeding on the higher heparin dose and place the benefit of aspirin on early recurrent stroke among patients alert at randomization. Context-specific causal models can thus be learned at the scale of Bayesian networks, and show for which patients a treatment or risk factor matters.

\end{abstract}

\section{Introduction}

Graphical models are a standard tool for describing how risk factors, treatments and health outcomes depend on one another. Bayesian networks (BNs) in particular are used in medicine for diagnosis, for prognosis and for the choice of treatment \citep{lucas2004bayesian,mclachlan2020bayesian,kyrimi2021comprehensive}. When the graph is learned from observational data, its edges can be read as direct causal relations under stated assumptions \citep{spirtes2000causation,pearl2009causality}. For categorical variables a BN pairs a directed acyclic graph (DAG) with a conditional probability table for every variable, and score-based discovery selects the graph that maximizes a penalized likelihood.

A conditional probability table has one row for every configuration of the parents, and each row carries its own parameters. A parent that matters only in some configurations appears as rows that coincide. In health data this is a frequent situation. A risk factor can act in one age group and not in another, and a treatment can help one group of patients only, which is what epidemiology calls effect modification \citep{vanderweele2009distinction}. The corresponding property of a probability model is context-specific independence \citep{boutilier1996context}. In a BN it stays hidden in the numbers of the tables. The graph does not display it. The learner estimates and penalizes every row separately, so such rows are neither detected nor used. Staged trees \citep{smith2008conditional,collazo2018chain} make the independence part of the model by colouring the vertices of the event tree, so that vertices with the same colour share the conditional distribution of the next variable. They contain BNs as a special case.

The richer class is harder to learn. A staged tree is specified by an order of the variables and, for each variable, by a partition of all configurations of the variables that precede it, whose number grows exponentially down the tree. Current learners fix an order, build the complete tree and merge its vertices level by level. The order is supplied by the user, searched greedily, or searched exhaustively by a dynamic programme that runs the level-wise learner once per subset of variables. Both costs are exponential in the number of variables. In practice staged trees are learned for about a dozen variables when the order is given or searched greedily, and for fewer when it is searched exhaustively. Exact BN learners handle twenty to thirty. A second difficulty concerns the score. The Bayesian information criterion (BIC) penalizes a staging only through how many stages it has, so stagings that group the configurations differently into as many stages pay the same penalty. Such stagings are exponentially many in the number of configurations, and a learner that maximizes BIC well finds one that fits chance differences in the sample.

This paper reorganizes learning around the parent sets of the variables. A staging can be insensitive to some of the preceding variables. The variables it is sensitive to form a parent set, and the staging is a partition of the configurations of that parent set alone. A staged tree is then the same model as a DAG whose every vertex carries a partition of its parent configurations, which we call a staged DAG, and neither the model nor its score depends on the order in which the tree is drawn. Learning then has two steps. For every variable and candidate parent set, the best partition of the parent configurations is found by branch and bound or, when the variable is binary, by a dynamic programme that is exact for any number of configurations. These local scores are combined with the dynamic programme over subsets of \citet{silander2006simple}. A prior that is uniform over parent sets and over the partitions of their configurations completes the score. The partitions are part of the model and the score chooses them together with the graph. Rows that coincide are therefore found during learning and share their parameters. The graph alone does not display them. They are shown by the dependence subtree of each vertex, a small coloured tree over its parents, and by dashed edges. Probabilities, interventional distributions and context-specific independences are then computed from the staged DAG with BN machinery, without building the tree.

In simulations the learner matches or improves the exhaustive order search on eight variables at a hundredth of its cost and learns twenty variables in under two seconds. With the prior it predicts as well as an exact BN learner when the data have context-specific structure, with about a third fewer parameters. An audit of 202 BNs from the literature finds that half of their edges carry an asymmetric independence in the published conditional probability tables. The method is applied to the International Stroke Trial, where randomization supplies part of the true graph. With the prior the learner gives the two randomized treatments no parents, while under BIC alone each receives four. The staged DAG predicts better than the BN. Its stages reproduce the excess bleeding on the higher heparin dose reported by the trial, and place the benefit of aspirin on early recurrent stroke among patients alert at randomization. For practitioners, context-specific models can be learned at the scale of BNs, provided BIC is paired with a prior over partitions. The staged DAG, and not the tree, is then the object to report and to compute with.

\section{Related work}\label{sec:related}

\subsection{Staged trees and their learning}

Staged trees describe discrete processes by an event tree whose vertices are grouped into stages with equal transition probabilities \citep{smith2008conditional}, and their coalesced form is the chain event graph \citep{collazo2018chain}. They contain BNs, whose stagings are determined by a DAG. They also express context-specific, partial and local independences that no DAG can \citep{varando2025aldag}. Their equivalence classes are characterized through local swap operations \citep{gorgen2018equivalence}. The models are curved exponential families whose dimension is the number of free parameters \citep{gorgen2022curved}, and parameter sensitivity propagates through the tree by a differential calculus \citep{gorgen2015differential}. CStrees, whose stages are defined by contexts, admit a DAG-based representation and a graphical characterization of equivalence \citep{duarte2025representation}.

Learning is usually split into the order and the stagings. For a fixed order the vertices of each level are merged agglomeratively under a Bayesian score \citep{freeman2011bayesian}, by backward hill climbing, clustering of the empirical distributions or $k$-means \citep{carli2022stagedtrees}, or by hierarchical clustering on the simplex \citep{shoaib2026estimating}. The order has been searched by dynamic programming over subsets of variables \citep{silander2013dynamic,cowell2014causal}, with the level-wise learner run on the full predecessor set of every subset and therefore for few variables. Scalability has been sought by restricting the model space to trees with few dependencies per level \citep{leonelli2022highly} or to simple staged trees with a readable coalesced graph \citep{leonelli2024structural}, and by starting from a BN learned with standard tools \citep{carli2023new,leonelli2024contextspecific}. Incomplete data are handled by expectation maximization over the staging \citep{carter2024learning}, and the stability of the learned staging across algorithms and scores has been examined in an applied setting \citep{leonelli2024robust}. None of these learners has an optimality guarantee beyond a fixed order, and all operate on the complete tree.

Staged trees have been read causally since the manipulation calculus for chain event graphs \citep{thwaites2010causal}. Causal discovery with staged trees is developed in \citet{leonelli2023context}, together with a partial description of their equivalence class and a distance between trees based on their causal statements. Causal effects are estimated in a Bayesian framework \citep{cremaschi2026bayesian} and through propensity-score stratification of the tree \citep{varando2025staged}. Applications include health data on fungal infections \citep{filigheddu2024using}, discrete longitudinal data \citep{carter2025staged} and fear during the COVID-19 pandemic \citep{leonelli2024learning}. The last of these uses the asymmetry-labelled DAG, which attaches to a learned staged tree the DAG of the variables each staging depends on, with edge labels for the type of asymmetric independence \citep{varando2025aldag}. The present paper takes that graph as its primary object.

\subsection{Local structure in BNs}

Context-specific independence was formalized by \citet{boutilier1996context} together with tree-structured conditional probability tables, and it is exploited in inference by contextual variable elimination \citep{poole2003exploiting}. Learning with local structure uses description-length scores for tree-structured tables \citep{friedman1996learning} and Bayesian scores for decision trees and decision graphs \citep{chickering1997bayesian}, a decision graph being equivalent to a partition of the parent configurations. In decision trees with a binary response, the best split of the categories of a predictor into two groups joins categories that are consecutive in the order of their response rates \citep{breiman1984classification}, and optimal partitions into any number of groups have the same form for concave impurity functions \citep{chou1991optimal,burshtein1992minimum}. Labelled DAGs record context-specific independences as edge labels \citep{pensar2015labeled}, and local partial independence, in which rows of a table coincide only for some values of a parent, has been studied for learning \citep{pensar2016role}. DAGs, CStrees, labelled DAGs and staged trees form a chain of inclusions \citep{duarte2025representation}.

Exact learning with local structure follows the pattern of exact BN learning. A local score is computed for every candidate parent set with the local structure optimized inside it, and the parent sets are combined by an exact DAG search. The local structure is optimized by branch and bound for labelled DAGs \citep{hyttinen2018structure} and by dynamic programming for decision trees \citep{talvitie2018finding,talvitie2019learning}. Partition DAGs allow arbitrary partitions of the parent configurations and coincide with the staged DAGs of Section~\ref{sec:rep}. \citet{pensar2018exact} learn them with a marginal likelihood and a prior that is uniform over the number of classes and then over the partitions with that number. Their recursion over partitions is reported feasible for up to four binary parents per vertex. This paper shows that partition DAGs are the staged trees over all orders. It gives a branch and bound for BIC and, for binary variables, an exact dynamic programme. It also documents that BIC alone overfits in this class. \citet{pensar2018exact} also note the difficulty of learning chain event graphs that predict better than BNs, and Section~\ref{sec:experiments} relates this to the score and not to the model class.

\subsection{Exact structure learning and structure priors}

Score-based learning of BNs relies on decomposable scores such as BIC \citep{schwarz1978estimating} and the Bayesian Dirichlet scores \citep{heckerman1995learning}. The score is maximized exactly by dynamic programming over subsets of variables \citep{koivisto2004exact,silander2006simple}, by integer programming with cutting planes \citep{cussens2011bayesian,bartlett2017integer} and by shortest-path search in the order graph \citep{yuan2013learning}, with pruning rules for candidate parent sets \citep{decampos2011efficient} and approximate scoring for thousands of variables \citep{scanagatta2015learning}. Order-based search is a heuristic alternative \citep{teyssier2005ordering} and underlies Markov chain Monte Carlo over structures \citep{friedman2003being}. All these methods take a table of local scores as input, so they can be reused here.

The structure prior affects what exact learners return. A uniform prior over DAGs favours dense graphs, and priors that are uniform over the size of the parent set perform better across scores and data sets \citep{eggeling2019structure}. Description lengths \citep{friedman1996learning} and structure priors over decision trees \citep{talvitie2019learning} play this role for local structures. The prior of Section~\ref{sec:prior} plays it for the partitions of a staged DAG.

\section{Setting and definitions}\label{sec:setting}

A staged tree describes a joint distribution of discrete variables through the conditional distribution of each variable given the preceding ones, and groups the configurations of the preceding variables that share that distribution. This section fixes the notation for these objects and for the score that compares them.

\subsection{Staged trees}

Let $X=(X_1,\dots,X_n)$ be discrete random variables, where $X_i$ takes $k_i\geq 2$ values in a finite set $\cX_i$. For $A\subseteq[n]=\{1,\dots,n\}$ we write $X_A=(X_j)_{j\in A}$ and $\cX_A=\prod_{j\in A}\cX_j$, with the convention that $\cX_\emptyset$ contains a single empty configuration. For $x\in\cX_{[n]}$, $x_A$ denotes the restriction of $x$ to the coordinates in $A$.

Given an order of the variables, taken to be $X_1,\dots,X_n$ unless stated otherwise, the event tree is the rooted tree whose vertices at depth $i-1$ are the configurations of the first $i-1$ variables. The edges leaving such a vertex are labelled by the values of $X_i$. We write $V_i=\cX_{[i-1]}$ for the set of vertices at depth $i-1$, so that $V_1$ contains only the root and each $v\in V_i$ has $k_i$ outgoing edges. The root-to-leaf paths correspond one to one to the configurations in $\cX_{[n]}$.

\begin{definition}\label{def:st}
A staged tree is an event tree together with a partition $\cU_i$ of $V_i$ for every $i\in[n]$. The blocks of $\cU_i$ are the stages of $X_i$, and $u_i(v)$ denotes the stage containing $v\in V_i$. The staged tree model $\cM(\cU)$ is the set of distributions on $\cX_{[n]}$ of the form
\begin{equation}\label{eq:st-model}
P(x)=\prod_{i=1}^{n}\theta_{u_i(x_{[i-1]})}(x_i),\qquad x\in\cX_{[n]},
\end{equation}
where $\theta_u=(\theta_u(x))_{x\in\cX_i}$ is a probability vector with positive entries for every stage $u\in\cU_i$.
\end{definition}

Vertices in the same stage share the conditional distribution of the next variable, $\theta_u(x)=P(X_i=x\mid X_{[i-1]}=v)$ for $v\in u$. Only vertices at the same depth can be in the same stage, so the trees considered here are the stratified staged trees of \citet{collazo2018chain}, as learned in practice \citep{carli2022stagedtrees}. If every $\cU_i$ has a single block the variables are independent, and if every $\cU_i$ consists of singletons the model is saturated. A BN over a DAG compatible with the order is the staged tree in which $v,v'\in V_i$ share a stage exactly when they agree on the parents of $X_i$. Context-specific and other asymmetric independences correspond to other stagings \citep{smith2008conditional,varando2025aldag}. Every stage carries a free probability vector, so the number of free parameters is
\begin{equation}\label{eq:dim}
\dim\cM(\cU)=\sum_{i=1}^{n}|\cU_i|\,(k_i-1),
\end{equation}
which is the dimension of the model \citep{gorgen2022curved}.

\begin{figure}[t]
\centering
\includegraphics[width=0.95\textwidth]{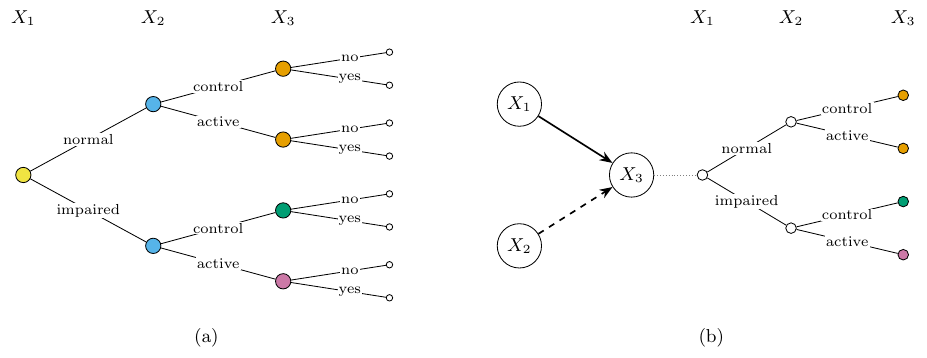}
\caption{(a) Staged tree of Example~\ref{ex:running} with the order $(X_1,X_2,X_3)$, where $X_1$ is renal function, $X_2$ the treatment and $X_3$ the adverse event. Vertices of the same colour are in the same stage. (b) The staged DAG of the same model. The dashed edge carries an asymmetric independence, here a context-specific one. The dependence subtree of $X_3$ has its leaves coloured as the vertices at the last level of the tree.}
\label{fig:example}
\end{figure}

\begin{example}\label{ex:running}
Let $X_1$ record whether the renal function of a patient is normal or impaired, $X_2$ a randomized treatment (control or active) and $X_3$ an adverse event (no or yes). Suppose that $X_2$ has a single stage and that the four vertices in $V_3$ are staged as $\{(\text{normal},\text{control}),(\text{normal},\text{active})\}$, $\{(\text{impaired},\text{control})\}$ and $\{(\text{impaired},\text{active})\}$ (Figure~\ref{fig:example}(a)). The treatment is then independent of renal function, as randomization implies, and the adverse event depends on the treatment when renal function is impaired but not when it is normal. The model has $1+1+3=5$ free parameters. A BN in which the adverse event has both variables as parents needs six, because it estimates the two rows for normal renal function separately.
\end{example}

\subsection{Score}

Let $\cD$ consist of $N$ complete observations $x^{(1)},\dots,x^{(N)}$ of $X$. For $v\in V_i$ and $x\in\cX_i$ let $N_i(v,x)$ be the number of observations with $x^{(r)}_{[i-1]}=v$ and $x^{(r)}_i=x$. For a stage $u\in\cU_i$ let $N_i(u,x)=\sum_{v\in u}N_i(v,x)$ and $N_i(u)=\sum_{x}N_i(u,x)$. The log-likelihood $\sum_{i}\sum_{u\in\cU_i}\sum_{x}N_i(u,x)\log\theta_u(x)$ is maximized by $\hat\theta_u(x)=N_i(u,x)/N_i(u)$ whenever $N_i(u)>0$. Its maximum is conveniently written through the function
\begin{equation}\label{eq:h}
h(c)=\sum_{x}c_x\log c_x-c_+\log c_+,\qquad c_+=\sum_x c_x,
\end{equation}
defined for vectors of counts $c=(c_x)_{x\in\cX_i}$ with $0\log 0=0$, as $\hat\ell(\cU)=\sum_i\sum_{u\in\cU_i}h(N_i(u,\cdot))$, where $N_i(u,\cdot)$ is the vector of counts of $X_i$ in stage $u$. We use the score
\begin{equation}\label{eq:score}
\operatorname{score}(\cU)=\hat\ell(\cU)-\frac{\log N}{2}\sum_{i=1}^{n}|\cU_i|\,(k_i-1),
\end{equation}
which equals minus one half of the BIC of \citet{schwarz1978estimating}, so that the staged tree with the largest score is selected. The score is a sum over the variables of the terms
\begin{equation}\label{eq:level-score}
s_i(\cU_i)=\sum_{u\in\cU_i}h(N_i(u,\cdot))-\frac{\log N}{2}\,|\cU_i|\,(k_i-1),
\end{equation}
in which the stages of $X_i$ enter only through their counts and their number.

\begin{remark}
With independent Dirichlet priors on the stage vectors, the log marginal likelihood of a staged tree is also a sum over stages of a function of $N_i(u,\cdot)$ \citep{freeman2011bayesian,collazo2018chain}. The results of Section~\ref{sec:rep} and the dynamic programme of Section~\ref{sec:dp} rely only on this additivity and apply to that score too. The branch and bound of Section~\ref{sec:local} would need an upper bound in place of Lemma~\ref{lem:subadd}, and Proposition~\ref{prop:binary} is proved for \eqref{eq:score} only. We work with \eqref{eq:score} because it has no hyperparameters and is the default of the learners we compare with.
\end{remark}

The function $h$ is the maximum of $\sum_x c_x\log\theta_x$ over probability vectors $\theta$, which gives the inequality behind both the greedy and the exact partition searches of Section~\ref{sec:local}. All proofs are in Section~S1 of the Supplementary Material.

\begin{lemma}\label{lem:subadd}
For count vectors $a$ and $b$ of the same length, $h(a+b)\leq h(a)+h(b)$.
\end{lemma}

Pooling two stages therefore never increases the maximized log-likelihood, and a merge is worth making only for its saving of $(k_i-1)\log N/2$ in the penalty.

\section{Staged directed acyclic graphs}\label{sec:rep}

A staging at depth $i-1$ is a partition of all configurations of the preceding variables, but it may ignore some of them. The variables it does not ignore form a parent set, and the staging is a partition of the configurations of that parent set alone. This section makes the correspondence precise and shows that the score does not depend on the order of the variables.

\subsection{Relevant sets and staged DAGs}

\begin{definition}\label{def:relevant}
Let $\cU$ be a partition of $V_i=\cX_{[i-1]}$, and let $u(v)$ be the block containing $v$. A variable $X_j$ with $j<i$ is irrelevant for $\cU$ if $u(v)=u(v')$ for every pair $v,v'\in V_i$ that differ only in their $j$-th coordinate, and relevant otherwise. The relevant set of $\cU$ is $R(\cU)=\{j<i:\ X_j \text{ is relevant for } \cU\}$.
\end{definition}

For $S\subseteq[i-1]$ and a partition $\Pi$ of $\cX_S$, the staging induced by $\Pi$ is the partition
\begin{equation}\label{eq:induced}
\cU(\Pi)=\big\{\{v\in V_i:\ v_S\in B\}:\ B\in\Pi\big\}
\end{equation}
of $V_i$, in which $v$ and $v'$ share a stage exactly when $v_S$ and $v'_S$ lie in the same block of $\Pi$. We call $\Pi$ reduced if every $X_j$ with $j\in S$ is relevant for $\cU(\Pi)$, that is, if $\Pi$ cannot be written as a partition of the configurations of a proper subset of $S$.

\begin{proposition}\label{prop:rep}
Let $\cU$ be a partition of $V_i$ and $S=R(\cU)$. There is a unique partition $\Pi$ of $\cX_S$ with $\cU=\cU(\Pi)$, namely the one with blocks $\{v_S:\ v\in u\}$ for $u\in\cU$, and this $\Pi$ is reduced. Moreover, if $\cU=\cU(\Pi')$ for a partition $\Pi'$ of $\cX_{S'}$ with $S'\subseteq[i-1]$, then $S\subseteq S'$.
\end{proposition}

The relevant set is thus the smallest set of variables that can describe the staging. By Proposition~\ref{prop:rep} a staged tree is the same object as a collection $(S_i,\Pi_i)_{i\in[n]}$ in which $S_i\subseteq[i-1]$ and $\Pi_i$ is a reduced partition of $\cX_{S_i}$. The sets $S_i$ are the parent sets of a DAG compatible with the order of the tree, which is the graph that \citet{varando2025aldag} attach to a staged tree, and the model \eqref{eq:st-model} becomes
\begin{equation}\label{eq:bn-partition}
P(x)=\prod_{i=1}^{n}\theta_{i,\Pi_i(x_{S_i})}(x_i),\qquad x\in\cX_{[n]},
\end{equation}
where $\Pi_i(x_S)$ denotes the block of $\Pi_i$ containing $x_S$ and $\theta_{i,B}$ is a probability vector on $\cX_i$ for every block $B\in\Pi_i$. This is a BN whose conditional probability tables have identical rows within each block of $\Pi_i$, the partition form of local structure studied by \citet{chickering1997bayesian} and \citet{pensar2018exact}.

\begin{definition}\label{def:sdag}
A staged DAG on $[n]$ is a pair $(G,\Pi)$ in which $G$ is a DAG on $[n]$ with parent sets $S_1,\dots,S_n$ and $\Pi=(\Pi_1,\dots,\Pi_n)$ assigns to every vertex a reduced partition $\Pi_i$ of $\cX_{S_i}$. Its model is the set of distributions of the form \eqref{eq:bn-partition}. The dependence subtree of $X_i$ is the event tree of the variables $X_{S_i}$, taken in any order, with its leaves coloured by the blocks of $\Pi_i$.
\end{definition}

In a staged DAG every vertex carries a small coloured tree showing how its conditional distribution depends on its parents. The leaves of the dependence subtree of $X_i$ are the $\prod_{j\in S_i}k_j$ parent configurations, so the staged DAG needs $\sum_i\prod_{j\in S_i}k_j$ leaves instead of the $\prod_j k_j$ paths of the tree. Its number of free parameters is $\sum_i|\Pi_i|(k_i-1)$, as in \eqref{eq:dim}. When every $\Pi_i$ consists of singletons the staged DAG is a BN. The asymmetry-labelled DAG of \citet{varando2025aldag} is the graph $G$ with edge labels read from $\Pi$, and the partition DAG of \citet{pensar2018exact} is the same pair $(G,\Pi)$ with partitions that need not be reduced.

\begin{example}\label{ex:running2}
In Example~\ref{ex:running} the staging of $X_2$ has relevant set $\emptyset$, and the staging of $X_3$ has relevant set $\{1,2\}$ with a partition of $\cX_{\{1,2\}}$ into three blocks. The staged DAG has the two edges $X_1\to X_3$ and $X_2\to X_3$ (Figure~\ref{fig:example}(b)). The dependence subtree of $X_3$ has four leaves in three colours.
\end{example}

\subsection{Order invariance}

The representation \eqref{eq:bn-partition} no longer mentions the order of the variables, and this is what makes the learning problem tractable. For a parent set $S$, a block $B\subseteq\cX_S$ and $x\in\cX_i$, let $N_i(B,x)$ be the number of observations with $x^{(r)}_S\in B$ and $x^{(r)}_i=x$. The local score of the pair $(S,\Pi)$ is
\begin{equation}\label{eq:local-score}
s_i(S,\Pi)=\sum_{B\in\Pi}h(N_i(B,\cdot))-\frac{\log N}{2}\,|\Pi|\,(k_i-1).
\end{equation}

\begin{proposition}\label{prop:order}
Let $(G,\Pi)$ be a staged DAG with parent sets $S_1,\dots,S_n$. For every topological order $\sigma$ of $G$, the staged tree with order $\sigma$ and the stagings induced by $\Pi$ has the same model as $(G,\Pi)$ and score
\begin{equation}\label{eq:score-dag}
\operatorname{score}(G,\Pi)=\sum_{i=1}^{n}s_i(S_i,\Pi_i).
\end{equation}
Neither the model nor the score depends on $\sigma$.
\end{proposition}

Distinct topological orders of $G$ produce distinct trees, with their own vertices and stagings, that represent one model. In Example~\ref{ex:running} the tree drawn with the treatment first and renal function second has other vertices at its last level and the same five parameters. Conversely, by Proposition~\ref{prop:rep}, every staged tree over any order is the lifting of a staged DAG compatible with that order. The staged tree models over all orders are therefore the staged DAG models, and a search over DAGs makes a search over orders unnecessary.

\begin{remark}\label{rem:equiv}
Two staged DAGs may define the same model, as with the two orientations of a single edge whose partition consists of singletons. The equivalence classes of staged trees are characterized in \citet{gorgen2018equivalence}. The maximized log-likelihood and the dimension \eqref{eq:dim} are properties of the model. The score \eqref{eq:score-dag} therefore takes the same value on equivalent representations, and a learner may return any of them.
\end{remark}

\begin{remark}\label{rem:parents}
Adding a variable to a parent set without refining the partition changes neither the parameters of \eqref{eq:bn-partition} nor their number, which is $|\Pi_i|(k_i-1)$ whatever the size of $S_i$. Unlike a BN with full tables, a staged DAG pays for stages and not for parents. This is the source of the overfitting discussed in Section~\ref{sec:prior}.
\end{remark}

\subsection{Estimation, inference and independences}\label{sec:inference}

A staged DAG is a BN whose conditional probability tables are constant within blocks, so the computations available for BNs carry over with the parameters indexed by stages. The posterior mean of a stage parameter under a Dirichlet prior with concentration $\alpha$ on every value is
\begin{equation}\label{eq:smooth}
\hat\theta_{i,B}(x)=\frac{N_i(B,x)+\alpha}{N_i(B)+k_i\alpha},
\end{equation}
which is used with $\alpha=1/2$ in all held-out evaluations of this paper. A query $P(X_A=a\mid X_B=b)$ is answered by expanding each dependence subtree into the table of $X_i$ given $X_{S_i}$ and running variable elimination or junction trees on $G$ \citep{koller2009probabilistic}, without building the tree. The independences of a staged DAG are those of $G$, read by $d$-separation, together with asymmetric ones read from the partitions \citep{varando2025aldag}. If for some configuration $x_{S_i\setminus\{j\}}$ of the other parents all configurations $(x_j,x_{S_i\setminus\{j\}})$, $x_j\in\cX_j$, lie in the same block of $\Pi_i$, then $X_i$ is independent of $X_j$ in that context, a context-specific independence. If only some of them share a block the independence is partial. An equality between configurations that differ in more than one parent is a local independence. An edge is called asymmetric if it carries at least one of them.

\subsection{Causal reading}\label{sec:causal}

A staged DAG is read causally in the same way as a causal BN, with the stages in place of the rows of the tables. Assume that the variables are causally sufficient, so that no unobserved variable is a common cause of two of them, and that the generating mechanism factorizes along a DAG as in \eqref{eq:bn-partition}. An intervention that sets $X_j$ to $x_j^*$ then removes the factor of $X_j$ and leaves the others untouched \citep{pearl2009causality},
\begin{equation}\label{eq:do}
P\big(x\mid \operatorname{do}(X_j=x_j^*)\big)=\mathbf{1}\{x_j=x_j^*\}\prod_{i\neq j}\theta_{i,\Pi_i(x_{S_i})}(x_i),
\end{equation}
which is the manipulation of \citet{thwaites2010causal} for chain event graphs written on the staged DAG. The partitions carry information a DAG lacks. If two configurations of $S_i$ differing only in $X_j$ lie in the same block of $\Pi_i$, then changing $X_j$ between the two values with the other parents fixed has no direct effect on $X_i$. In Example~\ref{ex:running} the treatment has no direct effect on the adverse event when renal function is normal.

The partitions also bear on the orientation of edges. Two orientations of an edge between $X_i$ and $X_j$ with full tables define the same model, which is why score-based discovery with BNs identifies a graph only up to Markov equivalence. With partitions this symmetry can break. Let $X_i$ have three values and $X_j$ two. The staged DAG with $X_i\to X_j$ and a partition of $\cX_i$ into two blocks has four free parameters. The orientation $X_j\to X_i$ admits only independence, with three parameters, and the saturated model, with five. A distribution in the first model that is not an independence thus takes four parameters in one direction and five in the other, so the score prefers the first as the sample grows. The same phenomenon is used for causal discovery with staged trees in \citet{leonelli2023context} and with labelled DAGs in \citet{hyttinen2018structure}. What the score identifies in this way is the most parsimonious representation, which need not be the causal one. Knowledge about the order is therefore imposed where available (Section~\ref{sec:application}).

\section{Structure learning}\label{sec:learning}

Proposition~\ref{prop:order} turns the search for a staged tree over an unknown order into the search for a staged DAG with a decomposable score, the problem solved by exact BN learners \citep{koivisto2004exact,silander2006simple}. The method first computes a local score for every variable and candidate parent set. It then combines the local scores into the best DAG, under a score completed with a prior.

\subsection{Local scores}\label{sec:local}

For a variable $X_i$ and a candidate parent set $S\subseteq[n]\setminus\{i\}$, the local score is the value of the best partition,
\begin{equation}\label{eq:best-partition}
s_i(S)=\max_{\Pi}\,s_i(S,\Pi),\qquad \Pi_i^*(S)\in\argmax_{\Pi}\,s_i(S,\Pi),
\end{equation}
where the maximum runs over the partitions of $\cX_S$, reduced or not. Two facts reduce the size of this problem and explain how parent sets behave under the score \eqref{eq:score}.

\begin{lemma}\label{lem:local}
Let $\cX_S^+$ be the set of configurations of $S$ observed in the data.
\begin{enumerate}
\item[(a)] The local score $s_i(S)$ is the maximum of $s_i(S,\Pi)$ over the partitions $\Pi$ of $\cX_S^+$.
\item[(b)] If $S\subseteq S'$ then $s_i(S)\leq s_i(S')$.
\end{enumerate}
\end{lemma}

By part (a) the partition problem has $m_i(S)=|\cX_S^+|$ objects, at most the smaller of $N$ and $\prod_{j\in S}k_j$. The unobserved configurations carry no counts and can be added to any block. Part (b) says that enlarging a candidate parent set never lowers its local score, because a partition of $\cX_S$ lifts to a partition of $\cX_{S'}$ with the same counts and the same number of blocks. The parent set returned by the learner is therefore the relevant set of $\Pi_i^*(S)$, not the candidate set $S$. Ties between a set and its subsets are broken in favour of the subset.

The problem \eqref{eq:best-partition} is solved exactly by branch and bound when $m_i(S)$ is at most a threshold $m_{\max}$. Beyond the threshold it is solved exactly by a dynamic programme when $X_i$ is binary, and by greedy backward merging otherwise. The greedy search starts from the partition of $\cX_S^+$ into singletons and repeatedly merges the pair of blocks $B,B'$ with the largest gain
\begin{equation}\label{eq:gain}
\Delta(B,B')=h\big(N_i(B,\cdot)+N_i(B',\cdot)\big)-h(N_i(B,\cdot))-h(N_i(B',\cdot))+\frac{\log N}{2}(k_i-1),
\end{equation}
until every remaining merge has negative gain. By Lemma~\ref{lem:subadd} the first three terms sum to at most zero, so each merge trades likelihood for the saving of one stage. This is the backward hill climbing of \citet{carli2022stagedtrees} applied to the configurations of $S$ instead of all configurations of the predecessors, and it costs $O(m^3k_i)$ operations for $m=m_i(S)$.

The exact search enumerates partitions of $\cX_S^+$ as restricted growth strings. The observed configurations $c_1,\dots,c_m$ are ordered by decreasing count and assigned one at a time to an existing block or a new one, so every partition is generated once. With $c_1,\dots,c_t$ assigned to $b$ blocks $B_1,\dots,B_b$, the partial value is
\begin{equation*}
L_t=\sum_{j=1}^{b}h(N_i(B_j,\cdot))-\frac{\log N}{2}\,b\,(k_i-1).
\end{equation*}
Each configuration still to be assigned can add at most its own term $h(N_i(c_{t'},\cdot))$, by Lemma~\ref{lem:subadd}, and the number of blocks can only grow. Every completion of the current assignment therefore has value at most
\begin{equation}\label{eq:bound}
L_t+\sum_{t'=t+1}^{m}h(N_i(c_{t'},\cdot)).
\end{equation}
Branches whose bound does not exceed the incumbent are pruned, and the incumbent is initialized with the greedy solution (Algorithm~\ref{alg:partition}). The worst-case cost is proportional to the Bell number $\Bell(m)$, the number of partitions of $m$ objects, but the bound prunes most of the search when the data separate the configurations clearly. The learner records which local problems were solved exactly, so that the user knows for which parent sets the local scores are guaranteed.

\begin{algorithm}[t]
\caption{Best partition of the configurations of a parent set}\label{alg:partition}
\begin{algorithmic}[1]
\Require counts $N_i(c,\cdot)$ for the observed configurations $c_1,\dots,c_m$ of $S$, sorted by decreasing $N_i(c_t)$; penalty $\lambda=(k_i-1)\log N/2$
\If{$m\leq m_{\max}$}
  \State run greedy backward merging with the gain \eqref{eq:gain}; store its partition as incumbent $\Pi^\circ$ with value $L^\circ$
  \State $\textsc{Assign}(1,\ \emptyset,\ 0)$ \Comment{depth-first enumeration of restricted growth strings}
\ElsIf{$k_i=2$}
  \State reorder $c_1,\dots,c_m$ by increasing share; $\Pi^\circ,L^\circ\gets$ solution of the recursion \eqref{eq:binary-dp} \Comment{binary variable}
\Else
  \State $\Pi^\circ,L^\circ\gets$ partition and value of greedy backward merging
\EndIf
\State \Return $\Pi^\circ$, $L^\circ$
\Statex
\Procedure{Assign}{$t$, blocks $B_1,\dots,B_b$, value $L$}
  \If{$t>m$}
    \If{$L>L^\circ$} $\Pi^\circ\gets\{B_1,\dots,B_b\}$, $L^\circ\gets L$ \EndIf
    \State \Return
  \EndIf
  \If{$L+\sum_{t'\geq t}h(N_i(c_{t'},\cdot))\leq L^\circ$} \Return \Comment{bound \eqref{eq:bound}} \EndIf
  \For{$j=1,\dots,b$} \Comment{put $c_t$ in an existing block}
    \State $\textsc{Assign}\big(t+1,\ (B_1,\dots,B_j\cup\{c_t\},\dots,B_b),\ L+h(N_i(B_j\cup\{c_t\},\cdot))-h(N_i(B_j,\cdot))\big)$
  \EndFor
  \State $\textsc{Assign}\big(t+1,\ (B_1,\dots,B_b,\{c_t\}),\ L+h(N_i(c_t,\cdot))-\lambda\big)$ \Comment{open a new block}
\EndProcedure
\end{algorithmic}
\end{algorithm}

A binary variable allows a faster exact search. Let $X_i$ take the values $x$ and $x'$, and call $N_i(c,x)/N_i(c)$ the share of the configuration $c$. The term $h(N_i(B,\cdot))$ of a block is minus its number of observations times the entropy of its share, and the entropy is a concave function. Under criteria of this kind an optimal grouping joins categories that are consecutive in the order of their shares \citep{breiman1984classification,chou1991optimal,burshtein1992minimum}. Proposition~\ref{prop:binary} states it for \eqref{eq:local-score}.

\begin{proposition}\label{prop:binary}
Let $X_i$ be binary and let the observed configurations $c_1,\dots,c_m$ of $S$ be ordered by increasing share. Then the problem \eqref{eq:best-partition} has a solution in which every block is a set of consecutive configurations.
\end{proposition}

The best partition into runs of consecutive configurations is found by a dynamic programme. Let $D_0=0$ and, for $j=1,\dots,m$,
\begin{equation}\label{eq:binary-dp}
D_j=\max_{0\leq t<j}\Big\{D_t+h\Big(\sum_{r=t+1}^{j}N_i(c_r,\cdot)\Big)-\frac{\log N}{2}\Big\},
\end{equation}
so that $D_j$ is the value of the best partition of $c_1,\dots,c_j$ into runs. Then $s_i(S)=D_m$ by Proposition~\ref{prop:binary}, and the blocks are recovered from the maximizing indices. The recursion takes $O(m^2)$ operations, against the Bell number of the general search, so the local score of a binary variable is exact at any size. The branch and bound is then needed only for variables with more than two values. Up to the threshold it is applied to binary variables as well, where the two searches return the same score.

\subsection{Combining local scores into a DAG}\label{sec:dp}

Once the local scores are available for all parent sets of size at most $K$, the best DAG is found with the dynamic programme of \citet{silander2006simple}. For $C\subseteq[n]\setminus\{i\}$ let
\begin{equation}\label{eq:bps}
b_i(C)=\max\{s_i(S):\ S\subseteq C,\ |S|\leq K\}
\end{equation}
be the best local score of $X_i$ among the parent sets contained in $C$. It satisfies the recursion $b_i(C)=\max\{s_i(C),\ \max_{j\in C}b_i(C\setminus\{j\})\}$, where the first term is omitted when $|C|>K$. Every DAG has a sink, a variable with no children, whose parents are among the remaining variables. The best score of a DAG on a set $U\subseteq[n]$ therefore obeys
\begin{equation}\label{eq:sink}
F(U)=\max_{i\in U}\big\{F(U\setminus\{i\})+b_i(U\setminus\{i\})\big\},\qquad F(\emptyset)=0.
\end{equation}

\begin{proposition}\label{prop:dp}
If the local scores \eqref{eq:best-partition} are exact, $F([n])$ is the maximum of $\operatorname{score}(G,\Pi)$ over the staged DAGs with in-degree at most $K$. The staged DAG $(G^*,\Pi^*)$ recovered from the maximizers in \eqref{eq:bps} and \eqref{eq:sink} attains it, as does its staged tree for any topological order of $G^*$. With $K=n-1$, $F([n])$ is the maximum of the score over all staged trees.
\end{proposition}

The guarantee is conditional on the local scores. When all variables are binary these are exact for every parent set, by Proposition~\ref{prop:binary}. When the local problems of other variables exceed $m_{\max}$ and are solved greedily, the dynamic programme still returns the best DAG for the local scores it is given, but that DAG is no longer certified optimal. The recursions \eqref{eq:bps} and \eqref{eq:sink} cost $O(n^22^n)$ operations and $O(n2^n)$ memory. This confines the dynamic programme to about thirty variables at best, and to twenty-two in our implementation. The local scores require $\sum_{k=0}^{K}\binom{n-1}{k}$ partition problems per variable. Other exact combiners accept the same table of local scores, in particular integer linear programming \citep{cussens2011bayesian,bartlett2017integer} and the shortest-path formulation of \citet{yuan2013learning}. They extend the method to larger $n$ at the price of a cap on the parent sets.

The exhaustive order search for staged trees \citep{silander2013dynamic,cowell2014causal}, as implemented by \citet{carli2022stagedtrees}, uses the sink recursion \eqref{eq:sink} with $b_i(C)$ replaced by the value of a staging of $X_i$ over all configurations of $C$, obtained by hill climbing. It solves $2^{n-1}$ staging problems per variable, each over $\prod_{j\in C}k_j$ configurations and each approximately. The recursion \eqref{eq:bps} solves $\sum_{k\leq K}\binom{n-1}{k}$ problems over at most $\max_j k_j^K$ configurations and reuses each solution across all supersets of $S$. When $K=n-1$ and the staging problems are solved exactly the two coincide, by Lemma~\ref{lem:local}(b).

\subsection{A prior over parent sets and partitions}\label{sec:prior}

The score \eqref{eq:score} charges $(k_i-1)\log N/2$ for every stage, whichever configurations the stage groups. All partitions of the $m$ configurations of a parent set with the same number of blocks therefore receive the same charge, and the score takes no account of how many of them were compared. There are $\Bell(m)$ partitions in all, a number that grows faster than exponentially with the number of parents, and an optimizer over such a space selects partitions that separate configurations by chance. The selected model then fits the training data better than the true one and predicts worse, which Section~\ref{sec:experiments} documents for \eqref{eq:score} and for the existing learners that target it. A BN with full tables is protected because each added parent multiplies the number of parameters, whereas a staged DAG can add parents at no cost in parameters (Remark~\ref{rem:parents}).

The remedy is a prior that spreads its mass uniformly at each level of the description. The size of the parent set is uniform on $\{0,\dots,K\}$, the set $S_i$ is uniform among the $\binom{n-1}{|S_i|}$ sets of that size, and the partition $\Pi_i$ is uniform among the $\Bell(m_i(S_i))$ partitions of the observed configurations of $S_i$. The log prior is additive over the variables, so the penalized score is
\begin{equation}\label{eq:pen-score}
\operatorname{score}^\pi(G,\Pi)=\sum_{i=1}^{n}\Big\{s_i(S_i,\Pi_i)-\log\binom{n-1}{|S_i|}-\log\Bell\big(m_i(S_i)\big)\Big\}.
\end{equation}
Up to an additive constant this is the log posterior of $(G,\Pi)$ when \eqref{eq:score} is the approximation of \citet{schwarz1978estimating} to the log marginal likelihood. The last term charges for the choice of partition, which \eqref{eq:score} leaves free. The two penalty terms depend on $S_i$ only. Algorithm~\ref{alg:partition} is therefore unchanged, and the dynamic programme runs on the penalized local scores $s_i^\pi(S)=s_i(S)-\log\binom{n-1}{|S|}-\log\Bell(m_i(S))$. Proposition~\ref{prop:dp} holds for $\operatorname{score}^\pi$, maximized over DAGs with arbitrary partitions.

The penalty acts as a multiplicity correction. The largest of $\Bell(m)$ candidate likelihoods overstates the evidence for the chosen partition, by an amount that grows with the logarithm of the number of candidates, and \eqref{eq:pen-score} subtracts that logarithm. For a binary variable with three binary parents the correction is $\log\Bell(8)\approx 8.3$, comparable to two extra stages at $N=3000$, and with four binary parents it is $\log\Bell(16)\approx 23.1$. Priors with the same purpose are used for decision-tree local structures in BNs \citep{friedman1996learning,talvitie2019learning}. The uniform-over-size component is the prior that \citet{eggeling2019structure} found to perform best for parent sets. Under \eqref{eq:pen-score} the local score is no longer monotone in $S$. The selected parent sets stop growing once $K$ exceeds the size the data support, and beyond that point the cap is a computational budget, not a modelling choice.

For partition DAGs, \citet{pensar2018exact} use a prior that is uniform over the number of stages and then over the partitions with that number. For a partition of $m=m_i(S_i)$ observed configurations into $b$ blocks it replaces $\log\Bell(m)$ in \eqref{eq:pen-score} by $\log m+\log\stirling{m}{b}$, where $\stirling{m}{b}$ is the Stirling number of the second kind. The new term depends on $b$, so it enters the bound \eqref{eq:bound} and the recursion \eqref{eq:binary-dp} (Section~S5). It is implemented too and selects almost the same models as \eqref{eq:pen-score} in the simulations and on the stroke trial (Table~S14).

\begin{remark}\label{rem:prior}
Since $m_i(S)$ counts observed configurations, the last term of \eqref{eq:pen-score} depends on the data through the support of $X_S$. Replacing $m_i(S)$ by $\prod_{j\in S}k_j$ gives a strict prior with the same algorithm, and the two coincide when all configurations of $S$ are observed. The prior is on pairs $(S,\Pi)$, so two representations of the same model may receive different mass, and the learner returns the one with the shorter description.
\end{remark}

\subsection{The learning procedure}\label{sec:background}

Algorithm~\ref{alg:learner} collects the steps. The parent sets are reduced to the relevant sets of the selected partitions, since a maximizing candidate set in \eqref{eq:bps} may contain variables that its partition ignores. The staged tree for any topological order of $G^*$ is obtained by lifting each $\Pi^*_i$ through \eqref{eq:induced}. Its last level has $\prod_{j\neq i_n}k_j$ vertices, where $i_n$ is the last variable, so it is built only for display or for comparison with other learners.

Background knowledge enters through the candidate parent sets. In causal discovery from health data it is common to arrange the variables in tiers, such as periods of the life course or the successive measurements of a trial, so that a variable may have parents in its own tier or in earlier ones only \citep{petersen2021data}. Tiers and forbidden edges are imposed by discarding the candidate parent sets that violate them before the dynamic programme runs. The uniform prior over parent sets is then taken over the $a_i$ parents that remain admissible for $X_i$, and $\binom{n-1}{|S|}$ becomes $\binom{a_i}{|S|}$ in \eqref{eq:pen-score}.

\begin{algorithm}[t]
\caption{Staged DAG learning via parent-set scoring}\label{alg:learner}
\begin{algorithmic}[1]
\Require data $\cD$, cap $K$, threshold $m_{\max}$, prior switch, optional tiers and forbidden edges
\For{$i=1,\dots,n$ and every admissible $S\subseteq[n]\setminus\{i\}$ with $|S|\leq K$}
  \State compute the counts $N_i(c,\cdot)$, $c\in\cX_S^+$
  \State obtain $\Pi_i^*(S)$ and $s_i(S)$ with Algorithm~\ref{alg:partition}
  \State if the prior is used, set $s_i(S)\gets s_i(S)-\log\binom{a_i}{|S|}-\log\Bell(m_i(S))$
\EndFor
\State compute $b_i(C)$ by \eqref{eq:bps} for all $i$ and $C$, with ties broken towards smaller sets
\State compute $F(U)$ by \eqref{eq:sink} for all $U\subseteq[n]$, recording the maximizing sink
\State backtrack from $U=[n]$ to obtain a topological order, the parent sets $S_i^*$ and the partitions $\Pi_i^*=\Pi_i^*(S_i^*)$
\State reduce every $S_i^*$ to the relevant set of $\Pi_i^*$
\State \Return the staged DAG $(G^*,\Pi^*)$ and, on request, the staged tree for the recorded order
\end{algorithmic}
\end{algorithm}

\section{Simulation study}\label{sec:experiments}

The study compares the parent-set learner with the existing staged tree learners and an exact BN learner on simulated data. A second part uses published networks, as they are and as generating models.

\subsection{Design}\label{sec:design}

Data are simulated from random staged DAGs. Each $X_i$, $i\geq 2$, receives a parent set of size uniform between one and $\min\{3,i-1\}$, drawn uniformly among the subsets of its predecessors of that size. It starts with one stage per parent configuration. Each stage is then merged, with probability $q$, into a stage of the same variable chosen at random. With $q=0$ the generating model is a BN, and with $q=0.5$ it has context-specific and partial independences. Stage probabilities are uniform on the simplex. The variables are binary, except in one experiment where each has two or three levels at random. The factors are $n\in\{8,12,16\}$, $N\in\{500,2000,10000\}$ and $q\in\{0,0.5\}$, with twenty replicates per cell and a test sample of $5000$ observations. No learner is told the order of the variables, with one exception.

The parent-set learner is run under the score \eqref{eq:score} with $K=2$, with $K=3$ and, for $n=8$, without a cap. It is also run under the penalized score \eqref{eq:pen-score} with $K=3$ and, for $n=8$, without a cap. A sixth variant runs the same dynamic programme on BN local scores, with one block per configuration and the $(k_i-1)\prod_{j\in S}k_j$ parameters of a full table. It returns the BIC-optimal BN with in-degree at most three. All variants use $m_{\max}=12$. With binary variables every local problem is thus solved exactly, by branch and bound up to twelve configurations and by the recursion \eqref{eq:binary-dp} beyond, with the same score from either. The competitors are the three learners of the reference implementation of staged trees \citep{carli2022stagedtrees}, in its development version 2.3.0.9999. Backward hill climbing on the full tree is given the generating order and is the exception mentioned above. The greedy order search adds one variable at a time to the tree, and the exhaustive order search is the dynamic programme over orders of Section~\ref{sec:dp}. The competitors are run at $n=8$ only, because of their cost. The generating structure, with parameters estimated on the training sample, is a further reference.

Three quantities summarize a fitted model. The first is $\Delta$BIC, the BIC of the selected model minus that of the generating structure on the training sample, which is negative when the selected structure scores better than the truth. The second is the held-out deficit, the log-likelihood of the test sample under the generating distribution minus that under the selected model with parameters \eqref{eq:smooth}, in nats per hundred observations. The nat is the unit of a log-likelihood taken with natural logarithms, so a difference of $x$ nats is a likelihood ratio of $\exp(x)$. The third is the F1 score of the selected directed edges against the true ones.

\subsection{Results}\label{sec:results}

\begin{table}[t]
\centering\small
\caption{Simulation results at $N=2000$, averaged over twenty replicates, for data with context-specific structure ($q=0.5$) and data generated by a BN ($q=0$). $\Delta$BIC is relative to the generating structure, the deficit is in nats per hundred test observations and F1 refers to the directed edges. The last four learners were run at $n=8$ only.}
\label{tab:sim}
\resizebox{\textwidth}{!}{\begin{tabular}{lrrrrrrrrr}
\toprule
 & \multicolumn{3}{c}{$n=8$} & \multicolumn{3}{c}{$n=12$} & \multicolumn{3}{c}{$n=16$}\\
\cmidrule(lr){2-4}\cmidrule(lr){5-7}\cmidrule(lr){8-10}
Learner & $\Delta$BIC & Deficit & F1 & $\Delta$BIC & Deficit & F1 & $\Delta$BIC & Deficit & F1\\
\midrule
\multicolumn{10}{l}{\textit{Context-specific structure, $q=0.5$}}\\
generating structure & 0.0 & 0.48 & 1.00 & 0.0 & 0.82 & 1.00 & 0.0 & 1.07 & 1.00 \\
BN, BIC, $K=3$ & 26.8 & 0.97 & 0.64 & 52.8 & 1.53 & 0.71 & 73.4 & 2.31 & 0.75 \\
staged DAG, BIC, $K=3$ & -37.1 & 1.22 & 0.64 & -74.3 & 2.76 & 0.61 & -103.6 & 4.35 & 0.61 \\
staged DAG, prior, $K=3$ & -26.0 & 0.86 & 0.71 & -41.1 & 1.60 & 0.76 & -46.7 & 2.22 & 0.78 \\
staged DAG, BIC, no cap & -120.2 & 6.21 & 0.37 & -- & -- & -- & -- & -- & -- \\
hill climbing, true order & -101.2 & 5.28 & 0.58 & -- & -- & -- & -- & -- & -- \\
greedy order search & -97.1 & 5.55 & 0.43 & -- & -- & -- & -- & -- & -- \\
exhaustive order search & -118.8 & 6.15 & 0.37 & -- & -- & -- & -- & -- & -- \\
\midrule
\multicolumn{10}{l}{\textit{BN, $q=0$}}\\
generating structure & 0.0 & 0.81 & 1.00 & 0.0 & 1.25 & 1.00 & 0.0 & 1.74 & 1.00 \\
BN, BIC, $K=3$ & -12.1 & 1.15 & 0.71 & -16.8 & 1.52 & 0.80 & -18.4 & 2.10 & 0.82 \\
staged DAG, BIC, $K=3$ & -69.3 & 1.56 & 0.64 & -124.6 & 3.10 & 0.66 & -177.1 & 4.72 & 0.65 \\
staged DAG, prior, $K=3$ & -58.4 & 1.39 & 0.71 & -99.6 & 2.31 & 0.79 & -130.4 & 2.83 & 0.79 \\
staged DAG, BIC, no cap & -175.8 & 7.86 & 0.37 & -- & -- & -- & -- & -- & -- \\
hill climbing, true order & -150.6 & 6.38 & 0.63 & -- & -- & -- & -- & -- & -- \\
greedy order search & -145.8 & 6.54 & 0.47 & -- & -- & -- & -- & -- & -- \\
exhaustive order search & -173.7 & 7.94 & 0.37 & -- & -- & -- & -- & -- & -- \\
\bottomrule
\end{tabular}
}
\end{table}

Table~\ref{tab:sim} reports the three quantities at $N=2000$ (Tables~S1 to~S4 give all three sample sizes). At $n=8$ the uncapped learner and the exhaustive order search maximize the same score over the same model class. The first returns the optimum, by Proposition~\ref{prop:dp}, because all its local scores are exact. The second builds its stagings by hill climbing. It reaches the optimal BIC in $7$ of the $120$ data sets and a worse one in the other $113$. The uncapped learner takes $0.05$ seconds on average against $5.5$. Under the penalized score, the runs with $K=3$ and without a cap select the same model in all $120$ data sets.

The existing staged tree learners overfit at every sample size. With $q=0.5$ the exhaustive order search attains a BIC $119$ points below that of the generating structure and a held-out deficit of $6.15$, against $0.48$ for the generating structure itself. Across sample sizes the deficits of the three existing learners are ten to fourteen times that of the generating structure (Table~S1). The uncapped parent-set learner under BIC behaves the same way, as it must, since it maximizes the same score. These four learners select between $14$ and $18$ spurious edges on structures with about eleven true ones. Capping the parent sets at $K=3$ lowers the deficit to $1.22$, yet the selected models still score $37$ BIC points below the truth. At $n=16$ the deficit of the capped learner is four times that of the generating structure.

The penalized score \eqref{eq:pen-score} removes the overfitting. Its deficit at $n=8$ is $0.86$, against $0.48$ for the generating structure, and its F1 is the highest at every $n$. The selected models have about $20\%$ fewer parameters than the truth and about two spurious edges on average, because stages that differ little are not separated at these sample sizes. Over all cells with $q=0.5$ the penalized learner beats the capped BIC learner on the test sample in $93\%$ of the replicates, and at $n=8$ it beats the exhaustive order search in every one.

Against the exact BN learner, on data with context-specific structure the penalized learner has the same deficit within sampling error at every $n$, the mean difference never exceeding one standard error, and the staged DAG is ahead in $52\%$ of the replicates. It uses about a third fewer parameters than the BN, whose selected models carry $15$ to $20\%$ more parameters than the truth. It also recovers the parent sets better, with an F1 of $0.76$ against $0.71$ at $n=12$. Of the recovered skeleton edges it orients $0.06$ more as in the generating DAG on average over the nine cells, with a standard error of $0.01$ for the paired difference, and $0.03$ more on a second set of samples (Table~S5).

When the generating model is itself a BN the ranking reverses. The BN learner has the smaller deficit, $1.95$ against $2.13$ at $n=8$ and $4.2$ against $5.5$ at $n=16$ averaged over $N$, and it is ahead in $84\%$ of the replicates (Tables~S3 and~S4). The two F1 scores differ by at most $0.04$, and the orientation accuracies do not differ on average (Table~S5). The price of the larger class is thus small at eight variables and reaches $30\%$ of the deficit at sixteen. The existing staged tree learners are not competitive in either case. With two or three levels per variable at $n=12$ the conclusions are unchanged (Table~S6).

Under BIC the selected model changes with every increase of the cap, in line with Lemma~\ref{lem:local}(b). At $n=12$ the deficit first falls, then grows, from $2.43$ at $K=3$ to $8.31$ at $K=5$. Under the penalized score the model selected with $K=3$ is also selected with $K=4$ and $K=5$ in all twenty replicates (Table~S7). Greedy merging remains the fallback for variables with more than two values. Its quality is assessed by switching the recursion \eqref{eq:binary-dp} off. Greedy merging alone then selects the model of the exact search in $80\%$ of the replicates, and one with nearly the same average deficit at the same cost (Table~S8).

Computing time was measured on a single core for $5000$ observations with $q=0.5$, as $n$ grows from $8$ to $20$ (Figure~S1). The cost of the existing learners grows with the number of vertices of the tree, which doubles with every binary variable. Hill climbing with a known order and the greedy order search take about a minute at $n=12$, and the exhaustive order search takes six seconds at $n=8$. With $K=3$ the parent-set learner takes $0.07$ seconds at $n=12$, $0.28$ at $n=16$ and $1.6$ at $n=20$. With $K=4$ it costs three to four times as much at the larger sizes. At $n=20$ the $23\,200$ local scores take about $0.6$ seconds and the dynamic programme about one second, so the latter is the bottleneck at the largest sizes the implementation handles.

\subsection{Networks from the literature}\label{sec:literature}

The bnRep repository \citep{leonelli2025bnrep} collects BNs published in the literature with their conditional probability tables, elicited from experts or estimated from data by the original authors. Each table is read as a vertex of a staged DAG whose partition groups the parent configurations with coinciding rows, and its edges are classified as in Section~\ref{sec:inference}. Half of the $4514$ edges of the $202$ discrete networks carry an asymmetric independence. The share rises to $62\%$ when rows within a total variation distance of $0.01$ are grouped, and to $71\%$ at $0.05$ (Table~S9). Context-specific independence is the most common form. The stagings need $38\%$ of the parameters of full tables, and only $10\%$ in the $30$ networks elicited from experts (Table~S10). In a second study the $115$ networks with $5$ to $20$ variables serve as generating models. With the prior, the staged DAG learner recovers the skeleton as well as the BN learner at every sample size and orients it better at small samples, with $0.71$ against $0.66$ of the recovered edges in the true direction at $N=500$. Its held-out deficit is lower on average, $16.7$ against $20.1$ nats per hundred observations at $N=500$, whereas the learner without the prior overfits (Table~S11).

\section{Application to a randomized trial in acute stroke}\label{sec:application}

The learner is applied to the International Stroke Trial, a randomized trial of aspirin and heparin in acute ischaemic stroke. A trial is a demanding test for causal discovery because part of the graph is known in advance. The treatments were allocated at random, so nothing measured before the allocation can be among their causes, and the calendar of the trial fixes the direction of most other edges. The application asks whether the learner respects what is known and what its stages add to the published analysis.

\subsection{Data and background knowledge}

The International Stroke Trial randomized $19\,435$ patients with acute ischaemic stroke in $467$ hospitals of $36$ countries between 1991 and 1996 \citep{ist1997}. In a factorial design, half of the patients were allocated aspirin, $300$~mg daily. Independently, half were allocated subcutaneous heparin twice daily, at a low dose of $5000$~IU or a medium dose of $12\,500$~IU. Treatment lasted up to $14$ days and the allocation was open. The outcome at six months was assessed blind to it. The individual records were later released as an open database for secondary analyses \citep{sandercock2011ist,sandercock2011data}, which we read from the copy distributed with the R package RESIDE \citep{field2026reside}.

We use sixteen variables, with the definitions of the trial report. Eight describe the patient at randomization. The first four are sex, age (under 70, 70 to 79, 80 or more), atrial fibrillation and level of consciousness (alert, or drowsy or unconscious). The fifth is the clinical stroke syndrome of the Oxfordshire classification \citep{bamford1991classification}, which is lacunar, partial anterior, posterior or total anterior. The few unclassified syndromes are counted as partial anterior, as in the report. The remaining three are systolic blood pressure (below 140~mmHg, 140 to 179, 180 or more, where 140 and 180~mmHg are 18.7 and 24.0~kPa), the delay from the onset of symptoms (up to 12 hours, 13 to 24, 25 to 48) and computed tomography before randomization (not done, done without a visible infarct, done with a visible infarct). These categories are the ones of the baseline table of the report, with adjacent classes merged. Two variables are the allocated treatments, aspirin (no, yes) and heparin (none, low dose, medium dose). Five are the events within 14 days of the main table of the report, namely recurrent stroke of ischaemic or unknown type, haemorrhagic stroke, transfused or fatal extracranial bleeding, pulmonary embolism and death. The last variable is the outcome at six months (dead, dependent, independent without full recovery, fully recovered). The database records sex as male or female and holds no information on gender.

The $984$ patients of the pilot phase are excluded because atrial fibrillation was not recorded for them. A further $147$ patients have no outcome at six months, which leaves $18\,304$. No patient combines a lacunar syndrome with impaired consciousness, so some parent configurations cannot occur.

The calendar of the trial supplies the tiers of Section~\ref{sec:background}. Sex and age come first. They are followed by the clinical state at randomization, the two treatments, the four events within 14 days other than death, death within 14 days and the outcome at six months. The treatments are not constrained to have no parents. Randomization implies they have none, and finding this out is a check on the learner. The staged tree over the sixteen variables would have two million leaves and is never built. The learner uses the prior of Section~\ref{sec:prior} with $K=4$ and $m_{\max}=18$ and takes eight seconds. The same model is selected with $K=5$ and with $m_{\max}$ of $12$ or $20$. With $m_{\max}=24$ the graph and the number of stages of every variable are unchanged and the penalized score rises by $0.2$ (Table~S12). Thirteen of the sixteen selected partitions are solved exactly. Twelve have at most eighteen observed configurations, and that of death within 14 days, binary with 23 of them, is solved by the recursion \eqref{eq:binary-dp}. Those of the delay, CT and the six-month outcome are solved greedily.

\subsection{The learned staged DAG}

\begin{figure}[t]
\centering
\includegraphics[width=0.92\textwidth]{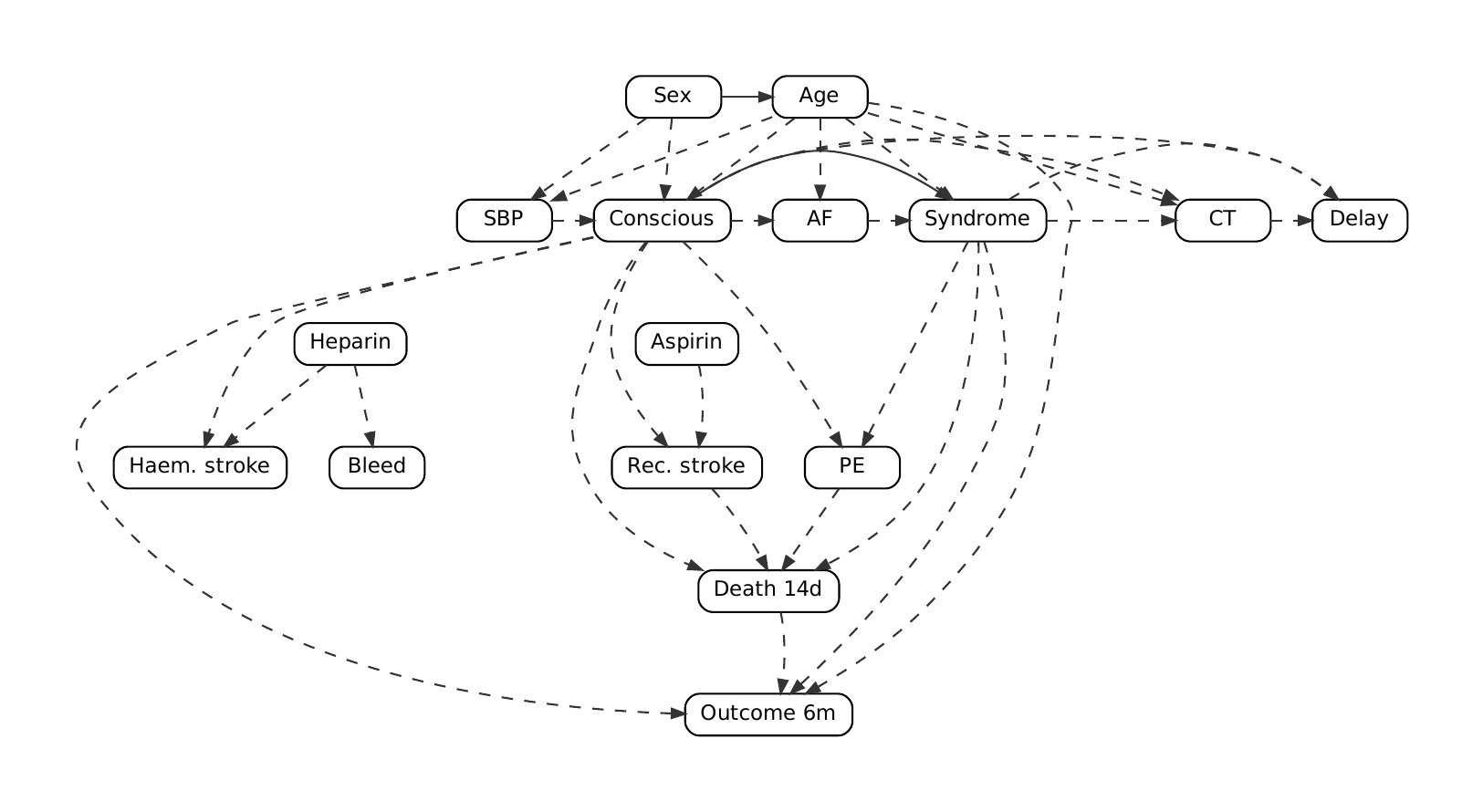}
\caption{Staged DAG learned from the stroke trial, drawn with one row per tier. Dashed edges carry an asymmetric independence and solid edges none. AF is atrial fibrillation, SBP systolic blood pressure, CT computed tomography before randomization and PE pulmonary embolism. Recurrent stroke, haemorrhagic stroke, bleeding and PE occur within 14 days.}
\label{fig:ist-dag}
\end{figure}

\begin{figure}[t]
\centering
\includegraphics[width=0.9\textwidth]{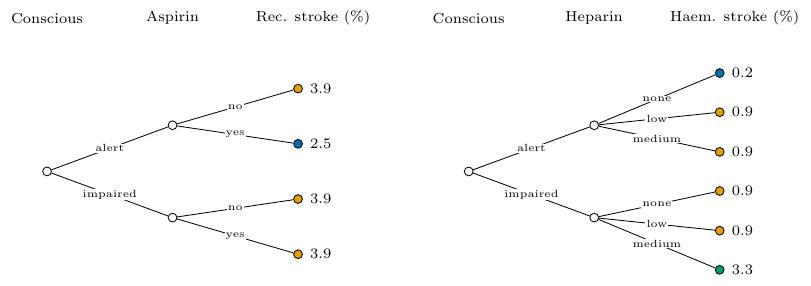}
\caption{Dependence subtrees of recurrent stroke (left) and haemorrhagic stroke (right) within 14 days. Leaves are coloured by stage, with colours specific to each tree. The number next to a leaf is the percentage of patients with the event in its stage, so that leaves with the same number are in the same stage.}
\label{fig:ist-subtrees}
\end{figure}

\begin{table}[t]
\centering\small
\caption{Stroke trial. The three events within 14 days that have a treatment among their parents, by parent configuration. The raw rate is the percentage of events among the patients with that configuration, and the stage rate the percentage in the stage to which the staged DAG assigns it.}
\label{tab:ist-rates}
\begin{tabular}{lllrrrr}
\toprule
Event within 14 days & Consciousness & Allocation & Patients & Events & Raw rate (\%) & Stage rate (\%)\\
\midrule
Recurrent stroke & alert & no aspirin & 7017 & 271 & 3.9 & 3.9 \\
 & alert & aspirin & 7020 & 177 & 2.5 & 2.5 \\
 & impaired & no aspirin & 2139 & 87 & 4.1 & 3.9 \\
 & impaired & aspirin & 2128 & 87 & 4.1 & 3.9 \\
\addlinespace
Haemorrhagic stroke & alert & no heparin & 7020 & 15 & 0.2 & 0.2 \\
 & alert & low dose & 3505 & 25 & 0.7 & 0.9 \\
 & alert & medium dose & 3512 & 44 & 1.3 & 0.9 \\
 & impaired & no heparin & 2132 & 21 & 1.0 & 0.9 \\
 & impaired & low dose & 1067 & 7 & 0.7 & 0.9 \\
 & impaired & medium dose & 1068 & 35 & 3.3 & 3.3 \\
\addlinespace
Extracranial bleeding & any & no heparin & 9152 & 37 & 0.4 & 0.5 \\
 & any & low dose & 4572 & 30 & 0.7 & 0.5 \\
 & any & medium dose & 4580 & 95 & 2.1 & 2.1 \\
\bottomrule
\end{tabular}

\end{table}

Figure~\ref{fig:ist-dag} shows the staged DAG, with $32$ edges and $104$ free parameters. Thirty of the edges carry an asymmetric independence and are drawn dashed, in $22$ cases a context-specific one. The other two are symmetric. Aspirin and heparin have no parents, as randomization requires. Three edges leave them, towards recurrent stroke, haemorrhagic stroke and extracranial bleeding. Figure~\ref{fig:ist-subtrees} shows the dependence subtrees of the first two, and Table~\ref{tab:ist-rates} sets the stages of all three beside the raw rates.

The benefit of aspirin on recurrent stroke within 14 days appears among alert patients only. The rate is $2.5\%$ for alert patients allocated aspirin and $3.9\%$ in the other three groups. With impaired consciousness the raw rates are $4.1\%$ with and without aspirin, from $87$ events in each group. The trial report gives the overall reduction, from $3.9\%$ to $2.8\%$ ($p<0.001$), and the staged DAG places it among alert patients. Bleeding rises with the dose of heparin. Haemorrhagic stroke has a rate of $0.2\%$ for alert patients without heparin, $3.3\%$ for patients with impaired consciousness on the medium dose and $0.9\%$ in the other four groups. Transfused or fatal extracranial bleeding has a rate of $2.1\%$ on the medium dose and $0.5\%$ otherwise. The report found both excesses with heparin, $1.2\%$ against $0.4\%$ for haemorrhagic stroke and $1.3\%$ against $0.4\%$ for extracranial bleeding (both $p<0.00001$). It advised against exceeding the low dose.

Three effects that the trial report describes as significant are absent from the graph. They are the reduction of recurrent stroke with heparin ($2.9\%$ against $3.8\%$, $p=0.005$), the reduction of pulmonary embolism with heparin ($0.5\%$ against $0.8\%$, $p=0.02$) and the excess of extracranial bleeding with aspirin ($1.1\%$ against $0.6\%$, $p=0.0004$). The learner asks for more evidence than significance at the $5\%$ level. With $N=18\,304$, BIC admits an additional parameter only when its likelihood-ratio test has $p<0.002$, and the prior adds the logarithm of the number of parent sets and partitions searched. The best staged DAGs that contain the three edges have penalized scores $5.1$, $7.1$ and $3.9$ nats below that of the learned one. The graph is thus a conservative summary of the trial. No edge joins a treatment to death within 14 days or to the outcome at six months. There the report found no clear difference for heparin and, for aspirin, a small reduction in death or dependency after adjustment for baseline severity ($p=0.03$). The rest of the graph is prognostic. Death within 14 days has seven stages over consciousness, the stroke syndrome, recurrent stroke and pulmonary embolism. The outcome at six months has ten stages over age, consciousness, syndrome and death within 14 days, where a BN would estimate $42$ rows.

\subsection{Comparison with a BN and with BIC alone}\label{sec:orientation}

\begin{table}[t]
\centering\small
\caption{Stroke trial. Edges, free parameters, number of parents given to the two randomized treatments, BIC and ten-fold cross-validated log-likelihood per patient of the staged DAG learned with the prior, the staged DAG learned under BIC alone and the BN learned by the same dynamic programme, all with the same tiers and $K=4$.}
\label{tab:ist}
\begin{tabular}{lrrrrr}
\toprule
Learner & Edges & Parameters & Parents of treatments & BIC & CV log-likelihood\\
\midrule
Staged DAG, prior & 32 & 104 & 0 & 380169 & -10.372\\
Staged DAG, BIC only & 53 & 130 & 8 & 379287 & -10.416\\
BN, BIC & 25 & 137 & 0 & 381645 & -10.397\\
\bottomrule
\end{tabular}

\end{table}

Table~\ref{tab:ist} compares the staged DAG with the BN learned by the same programme under the same tiers, and with the staged DAG learned under BIC without the prior. The BN has $25$ edges, $19$ of which are in the staged DAG, and $137$ parameters against $104$. It also leaves the treatments without parents and has the same three edges out of them. It gives recurrent stroke aspirin as its only parent, since with full tables consciousness would add two parameters. The staged DAG keeps both parents with two stages. In ten-fold cross-validation the staged DAG is ahead of the BN by $0.026$ nats per patient, with a standard error of $0.002$ for the paired difference, which is $470$ nats over the sample.

The staged DAG learned without the prior has $53$ edges and the best BIC of the three. It gives each randomized treatment four parents. For aspirin they are syndrome, delay, CT and heparin. For heparin they are syndrome, blood pressure, delay and CT. These eight edges are known to be false. In each of the ten training samples of the cross-validation BIC alone again gives four parents to each treatment, and the prior gives none. The number grows with the cap, from four parents in all at $K=2$ to ten at $K=5$ (Table~S12). Each of the two parent sets has $108$ configurations grouped into four stages. BIC charges every partition of $108$ configurations into four blocks the same amount, and there are about $4\times10^{63}$ of them, so the selected one fits chance differences between groups of patients (Section~\ref{sec:prior}). This model contains the edges from heparin to recurrent stroke and pulmonary embolism that the prior leaves out, but not the one from aspirin to recurrent stroke. Out of sample it is $0.044$ nats per patient behind the staged DAG learned with the prior (standard error $0.004$) and $0.019$ behind the BN ($0.004$). The trial thus shows, on data where part of the truth is known, the ordering of the three learners found in the simulations.

\subsection{Causal and clinical reading}

Read through \eqref{eq:do}, the staged DAG says that allocating aspirin has no effect on recurrent stroke within 14 days for patients with impaired consciousness. It also says that the low dose of heparin has no effect on haemorrhagic stroke for those patients and none on extracranial bleeding for any patient. For these statements the causal reading does not rest on causal sufficiency. The treatments were randomized and consciousness was recorded before the allocation, so the stages of the three events compare randomized groups within a stratum fixed in advance. They are statements about allocation, as in the intention-to-treat analysis of the trial. They also come from a search over partitions, not from prespecified subgroups. The events within 14 days were recorded without blinding. These statements are hypotheses to be confirmed in independent data. The evidence for the stage of aspirin is modest. The learned model scores $1.9$ nats above the best model without the edge from consciousness to recurrent stroke, which leaves recurrent stroke without parents. The likelihood-ratio test of the interaction between aspirin and consciousness has $p=0.015$. A pooled analysis of this trial and the Chinese Acute Stroke Trial, with $40\,000$ patients, found no significant heterogeneity of the proportional reduction in recurrent ischaemic stroke across 28 subgroups, level of consciousness among them \citep{chen2000indications}. The edges among the variables measured at randomization, and those into death and the six-month outcome, are associations to which the usual caveats about unmeasured common causes apply. Ten of the edges join variables of the same tier, all measured at randomization. Their directions are left to the score, with log posterior odds between $0.3$ and $78$ (Table~S13), and are given no causal reading.

The analysis has three points of clinical interest. The first is a check that discovery from the data alone agrees with the trial where its findings are clear, namely no benefit of heparin on death or dependency and a bleeding risk that rises with the dose. The second is a compact description of risk. The subtree of haemorrhagic stroke separates three levels with a fifteen-fold range. Those of death and of the six-month outcome reduce $23$ and $42$ observed parent configurations to seven and ten groups of patients. The third is the candidate interaction between aspirin and consciousness, found without being asked for. The BN learned from the same data misses it. The patients were treated between 1991 and 1996 and none received thrombolysis \citep{sandercock2011ist}, so the estimated risks describe the care of that period. The results were compared with the published analyses of the trial. Stroke physicians did not assess them. The analysis illustrates the method on trial data and is not guidance for treatment.

\section{Discussion}\label{sec:discussion}

The results can be set against those of the work the method builds on. \citet{leonelli2022highly} obtain scalability by restricting the number of dependencies at each level. Under BIC alone such a restriction gives a held-out deficit that passes through a minimum at an intermediate cap and rises beyond it (Table~S7). \citet{cowell2014causal} judged the dynamic programme over orders suitable for small problems. Section~\ref{sec:results} finds that the implementation of that search is matched or improved by parent-set scoring in every data set at eight variables, and that the same recursion on parent-set scores reaches twenty variables in seconds. \citet{pensar2018exact} noted the difficulty of learning chain event graphs that predict better than BNs. For BNs, \citet{talvitie2019learning} found that decision-tree local structure improves prediction only when combined with a structure prior. Our results agree with both. In the simulations staged DAGs learned under BIC alone predict worse than BNs at every sample size, and under the prior they predict as well with fewer parameters when asymmetric structure is present. The stroke trial shows the same ordering of the three learners. It adds a failure that held-out likelihood does not reveal, namely parents for randomized treatments.

The contribution sits between two literatures. For staged trees, it replaces the search over orders and complete trees by a search over staged DAGs, whose DAG step is exact over all orders. It also identifies the overfitting of BIC, which affects the published learners for this class. For BNs with local structure, it identifies partition DAGs with staged trees over all orders, which makes the theory of equivalence, the causal reading and the applications developed for staged trees available to that literature. For applied work in health, the staged DAG with its dependence subtrees is a compact object to report. Each subtree is a small table of risk groups that a clinician or an epidemiologist can read without the tree.

The optimality guarantee covers the DAG search, every local problem of a binary variable and the local problems of the other variables with at most $m_{\max}$ observed configurations. In the application three of the sixteen selected parent sets are outside it, those of variables with three or four values. The graph and the number of stages of every variable are nevertheless the same for every threshold between $12$ and $24$ (Table~S12). The bound \eqref{eq:bound} must be tightened before such parent sets can be certified. The dynamic programme stops at twenty-two variables for memory reasons, and larger problems need the integer programming or shortest-path combiners. The prior guards against spurious partitions, which the simulations show to be the larger risk, but it is not calibrated to the sample size and is conservative at small samples. Within these limits, a staged tree seen as a staged DAG is learned with the exact algorithms of BNs, and context-specific models become available at the scale at which BNs are used.

\section*{Declaration of competing interest}
The author declares that he has no known competing financial interests or personal relationships that could have appeared to influence the work reported in this paper.

\section*{Ethics statement}
This study is a secondary analysis of the open database of the International Stroke Trial. In the trial, consent was obtained from every patient or from an appropriate proxy, under the procedures approved by the national and local ethics committees of the participating hospitals \citep{sandercock2011ist}. The database is fully anonymous, with all direct and indirect identifiers removed by the trialists, and it is distributed under an open licence. No further ethical approval was therefore required for the present analysis.

\section*{Data availability}
The simulation data are generated by the code. The database of the International Stroke Trial is openly available from Edinburgh DataShare \citep{sandercock2011data}. The code that implements the learner and reproduces every table and figure of the paper is provided as supplementary material.

\section*{Funding}
This work was supported by the Agencia Estatal de Investigaci\'on, Spain [grant number PID2023-153222OB-I00]. The funder had no involvement in the study design, the analysis, the writing of the article or the decision to submit it for publication.

\section*{Declaration of generative AI and AI-assisted technologies in the manuscript preparation process}
During the preparation of this work the author used Claude (Anthropic) to support the coding and writing. After using this tool, the author reviewed and edited the content as needed and takes full responsibility for the content of the published article.

\section*{CRediT authorship contribution statement}
\textbf{Manuele Leonelli:} Conceptualization, Methodology, Software, Formal analysis, Writing -- original draft, Writing -- review \& editing.

\section*{Acknowledgements}
The author thanks the International Stroke Trial Collaborative Group for sharing its database.

\bibliographystyle{elsarticle-num-names}
\bibliography{references}

\clearpage
\setcounter{section}{0}
\setcounter{table}{0}
\setcounter{figure}{0}
\setcounter{equation}{0}
\renewcommand{\thesection}{S\arabic{section}}
\renewcommand{\thetable}{S\arabic{table}}
\renewcommand{\thefigure}{S\arabic{figure}}
\renewcommand{\theequation}{S\arabic{equation}}
\renewcommand{\theHsection}{S\arabic{section}}
\renewcommand{\theHtable}{S\arabic{table}}
\renewcommand{\theHfigure}{S\arabic{figure}}
\renewcommand{\theHequation}{S\arabic{equation}}
\let\mainsection\section
\renewcommand{\section}{\FloatBarrier\mainsection}

\begin{center}
{\LARGE Supplementary material}
\end{center}
\bigskip

\noindent This supplement gives the proofs of the results of the main text. It also reports further results for the simulation study, the networks from the literature and the stroke trial, and a comparison with an alternative prior. Numbers of sections, equations, tables and figures without the prefix S refer to the main text.

\section{Proofs}\label{sec:proofs}

The proofs follow the order in which the results appear in Sections~\ref{sec:setting} to~\ref{sec:learning} of the main text.

\begin{pflemsubadd}
For a count vector $c$ with $c_+>0$, the function $\theta\mapsto\sum_x c_x\log\theta_x$ is maximized over probability vectors at $\theta_x=c_x/c_+$, where it equals $h(c)$, and $h(c)=0$ when $c_+=0$. Let $\theta^*$ attain the maximum for $a+b$. Then $h(a+b)=\sum_x a_x\log\theta^*_x+\sum_x b_x\log\theta^*_x\leq h(a)+h(b)$.
\end{pflemsubadd}

\begin{pfproprep}
Let $v,v'\in V_i$ with $v_S=v'_S$. They differ only in coordinates outside $S$, all of which are irrelevant. Changing these coordinates one at a time gives a sequence of vertices of $V_i$ from $v$ to $v'$ in which consecutive vertices differ in a single irrelevant coordinate and hence share a stage, so $u(v)=u(v')$. The stage of $v$ thus depends on $v_S$ only, the sets $\{v_S:\ v\in u\}$, $u\in\cU$, are disjoint and cover $\cX_S$, and the partition $\Pi$ they form satisfies $\cU(\Pi)=\cU$. If $\Pi''$ is a partition of $\cX_S$ with $\cU(\Pi'')=\cU$, each of its blocks $B$ equals $\{v_S:\ v_S\in B\}=\{v_S:\ v\in u\}$ for the stage $u=\{v:\ v_S\in B\}$, so $\Pi''=\Pi$. Every $j\in S$ is relevant for $\cU=\cU(\Pi)$ by the definition of $S$, so $\Pi$ is reduced. Finally, let $\cU=\cU(\Pi')$ for a partition $\Pi'$ of $\cX_{S'}$. Two vertices that differ only in a coordinate $j\notin S'$ have the same restriction to $S'$ and therefore the same stage, so every such $j$ is irrelevant and $S=R(\cU)\subseteq S'$.
\end{pfproprep}

\begin{pfproporder}
Let $\sigma$ be a topological order of $G$ and $\pred_\sigma(i)$ the set of variables that precede $X_i$ in $\sigma$, so that $S_i\subseteq\pred_\sigma(i)$. In the tree with order $\sigma$ the vertices at the level of $X_i$ are the configurations $v\in\cX_{\pred_\sigma(i)}$, and the staging induced by $\Pi_i$ places $v$ in the stage $\{v:\ v_{S_i}\in B\}$ for the block $B$ of $\Pi_i$ containing $v_{S_i}$. The factor of $X_i$ in \eqref{eq:st-model}, taken along $\sigma$, is therefore $\theta_{i,\Pi_i(x_{S_i})}(x_i)$, and the product is \eqref{eq:bn-partition}. The stage $\{v:\ v_{S_i}\in B\}$ has counts $N_i(B,\cdot)$ and the staging has $|\Pi_i|$ stages, so its term \eqref{eq:level-score} equals $s_i(S_i,\Pi_i)$. Summing over $i$ gives \eqref{eq:score-dag}, and neither expression involves $\sigma$.
\end{pfproporder}

\begin{pflemlocal}
(a) A block of a partition $\Pi$ of $\cX_S$ that contains only unobserved configurations has zero counts. It adds $h(0)=0$ to the likelihood term of \eqref{eq:local-score} and $(k_i-1)\log N/2$ to the penalty, so moving its configurations to a block with an observed configuration does not decrease the score. A partition whose every block contains an observed configuration has the same counts and number of blocks as the partition it induces on $\cX_S^+$. Conversely, a partition of $\cX_S^+$ extends to $\cX_S$, with the same counts and number of blocks, by adding the unobserved configurations to any of its blocks. (b) Let $\Pi$ attain $s_i(S)$ and define the partition $\Pi'$ of $\cX_{S'}$ with blocks $\{x_{S'}:\ x_S\in B\}$, $B\in\Pi$. Then $N_i(\{x_{S'}:\ x_S\in B\},\cdot)=N_i(B,\cdot)$ and $|\Pi'|=|\Pi|$, so $s_i(S')\geq s_i(S',\Pi')=s_i(S)$.
\end{pflemlocal}

\begin{pfbound}
Let $B'_1,\dots,B'_{b'}$ be the blocks of a completion, with $b'\geq b$ and $B_j\subseteq B'_j$ for $j\leq b$. Repeated use of Lemma~\ref{lem:subadd} gives $h(N_i(B'_j,\cdot))\leq h(N_i(B_j,\cdot))+\sum_{c\in B'_j\setminus B_j}h(N_i(c,\cdot))$ for $j\leq b$ and $h(N_i(B'_j,\cdot))\leq\sum_{c\in B'_j}h(N_i(c,\cdot))$ for $j>b$. Summing over $j$ and using $b'\geq b$ in the penalty gives \eqref{eq:bound}.
\end{pfbound}

\begin{pfpropbinary}
Write $n_t=N_i(c_t)$ for the size of $c_t$ and $p_t=N_i(c_t,x)/n_t$ for its share. For $\theta\in[0,1]$ let $f_\theta(p)=p\log\theta+(1-p)\log(1-\theta)$, with $0\log 0=0$. This is the log-likelihood per observation of a configuration with share $p$ when $X_i=x$ has probability $\theta$, and it is linear in $p$. It equals $-\infty$ for some $p$ when $\theta\in\{0,1\}$, which does not affect what follows.

By Lemma~\ref{lem:local}(a) we may take a solution $\Pi$ of \eqref{eq:best-partition} that is a partition of the observed configurations, so that every block has a share. Let $B_1,\dots,B_b$ be its blocks and $\theta_j$ the share of the pooled counts of $B_j$, so that $h(N_i(B_j,\cdot))=\sum_{c_t\in B_j}n_tf_{\theta_j}(p_t)$. Two blocks with the same share could be merged without changing the log-likelihood, which would save one penalty term. The $\theta_j$ are therefore distinct, and the blocks can be numbered so that $\theta_1<\dots<\theta_b$.

Assign every configuration $c_t$ to a block $j(t)$ that maximizes $f_{\theta_j}(p_t)$, the smallest such $j$ in case of ties. The maximum is finite, because the block that contains $c_t$ in $\Pi$ has a finite value. The sum $\sum_t n_tf_{\theta_{j(t)}}(p_t)$ is at least the log-likelihood of $\Pi$. The maximized log-likelihood of the new partition is at least this sum, since $h$ is a maximum over $\theta$, and the new partition has at most $b$ blocks. It is therefore a solution too.

For $j<l$ the difference $f_{\theta_l}(p)-f_{\theta_j}(p)=p\log(\theta_l/\theta_j)+(1-p)\log\{(1-\theta_l)/(1-\theta_j)\}$ is nondecreasing in $p$. Hence $j(t)$ is nondecreasing in $p_t$, and configurations with the same share receive the same block. Every block of the new partition is a set of consecutive configurations.

The same steps apply to the log-likelihood alone, once blocks with equal shares are merged. They show that for every $b$ the largest log-likelihood among the partitions of the observed configurations with at most $b$ blocks is attained by a partition into runs. A run with more than one configuration can be split into two runs, which does not lower the log-likelihood by Lemma~\ref{lem:subadd}. The largest log-likelihood among the partitions with exactly $b$ blocks is therefore also attained by a partition into runs, for every $b\leq m$.
\end{pfpropbinary}

\begin{pfpropdp}
Consider any DAG $G$ with parent sets $S_1,\dots,S_n$ of size at most $K$ and any partitions $\Pi_i$ of $\cX_{S_i}$, reduced or not. Then $\sum_i s_i(S_i,\Pi_i)\leq\sum_i s_i(S_i)$. Let $i_1,\dots,i_n$ be a topological order of $G$ and $U_t=\{i_1,\dots,i_t\}$. Since $S_{i_t}\subseteq U_{t-1}$, \eqref{eq:bps} gives $b_{i_t}(U_{t-1})\geq s_{i_t}(S_{i_t})$, and \eqref{eq:sink} gives $F(U_t)\geq F(U_{t-1})+b_{i_t}(U_{t-1})$. By induction $F([n])\geq\sum_i s_i(S_i)$. Conversely, backtracking through the maximizing sinks of \eqref{eq:sink} and the maximizing subsets of \eqref{eq:bps} produces an order and sets $S_i^*$ contained in the predecessors of $i$, of size at most $K$, with $\sum_i s_i(S_i^*)=F([n])$. These sets define a DAG, and the partitions $\Pi_i^*(S_i^*)$ attain the local scores. Let $R_i\subseteq S_i^*$ be the relevant set of $\Pi_i^*(S_i^*)$. By Proposition~\ref{prop:rep}, applied with $S_i^*$ in place of $[i-1]$, there is a reduced partition $\Pi_i^*$ of $\cX_{R_i}$ that induces the same grouping of the configurations of $S_i^*$, hence the same counts and the same number of blocks. The graph $G^*$ with parent sets $R_i$ is a subgraph of a DAG, so $(G^*,\Pi^*)$ is a staged DAG with in-degree at most $K$ and score $F([n])$, which is maximal by the first part. The statement about trees follows from Proposition~\ref{prop:order}. With $K=n-1$ there is no restriction on the parent sets, and by Proposition~\ref{prop:rep} every staged tree over any order is a staged DAG with the same score, so $F([n])$ is the best score of a staged tree.
\end{pfpropdp}

\section{Simulation study}\label{sec:sim}

Tables~\ref{tab:s1} and~\ref{tab:s2} give the results with $q=0.5$ at the three sample sizes, of which Table~\ref{tab:sim} of the main text shows $N=2000$. They add the parent-set learner under BIC with $K=2$ and the penalized learner without a cap, which selects the same models as with $K=3$. The deficits of the existing staged tree learners and of the uncapped learner under BIC are ten to fourteen times that of the generating structure at every sample size. With $K=2$ the search cannot reach parent sets of size three, and the deficit stops decreasing with $N$. At $n=8$ the deficits of the penalized learner are $4.62$, $0.86$ and $0.15$ for the three sample sizes. Those of the generating structure are $2.18$, $0.48$ and $0.09$.

\begin{table}[h]
\centering\small
\caption{Simulation results at $n=8$ and $q=0.5$, averaged over twenty replicates. $\Delta$BIC is relative to the generating structure, the deficit is in nats per hundred test observations and F1 refers to the directed edges of the staged DAG.}
\label{tab:s1}
\resizebox{\textwidth}{!}{\begin{tabular}{lrrrrrrrrr}
\toprule
 & \multicolumn{3}{c}{$N=500$} & \multicolumn{3}{c}{$N=2000$} & \multicolumn{3}{c}{$N=10000$}\\
\cmidrule(lr){2-4}\cmidrule(lr){5-7}\cmidrule(lr){8-10}
Learner & $\Delta$BIC & Deficit & F1 & $\Delta$BIC & Deficit & F1 & $\Delta$BIC & Deficit & F1\\
\midrule
generating structure & 0.00 & 2.18 & 1.00 & 0.00 & 0.48 & 1.00 & 0.00 & 0.09 & 1.00 \\
BN, BIC, $K=3$ & 12.5 & 4.69 & 0.50 & 26.8 & 0.97 & 0.64 & 48.6 & 0.16 & 0.81 \\
staged DAG, BIC, $K=2$ & -5.9 & 6.73 & 0.50 & 53.8 & 2.79 & 0.64 & 733.7 & 3.84 & 0.67 \\
staged DAG, BIC, $K=3$ & -41.3 & 6.19 & 0.55 & -37.1 & 1.22 & 0.64 & -21.8 & 0.21 & 0.76 \\
staged DAG, BIC, no cap & -116.9 & 27.65 & 0.33 & -120.2 & 6.21 & 0.37 & -120.4 & 1.27 & 0.49 \\
staged DAG, prior, $K=3$ & -22.3 & 4.62 & 0.63 & -26.0 & 0.86 & 0.71 & -14.0 & 0.15 & 0.84 \\
staged DAG, prior, no cap & -22.3 & 4.62 & 0.63 & -26.0 & 0.86 & 0.71 & -14.0 & 0.15 & 0.84 \\
hill climbing, true order & -100.2 & 20.95 & 0.57 & -101.2 & 5.28 & 0.58 & -101.1 & 1.18 & 0.60 \\
greedy order search & -94.9 & 21.50 & 0.35 & -97.1 & 5.55 & 0.43 & -59.9 & 1.34 & 0.38 \\
exhaustive order search & -116.3 & 24.87 & 0.31 & -118.8 & 6.15 & 0.37 & -118.1 & 1.32 & 0.48 \\
\bottomrule
\end{tabular}
}
\end{table}

\begin{table}[h]
\centering\small
\caption{Results at $n=12$ and $n=16$ with $q=0.5$, means over twenty replicates, for learners that scale past eight variables.}
\label{tab:s2}
\resizebox{\textwidth}{!}{\begin{tabular}{lrrrrrrrrr}
\toprule
 & \multicolumn{3}{c}{$N=500$} & \multicolumn{3}{c}{$N=2000$} & \multicolumn{3}{c}{$N=10000$}\\
\cmidrule(lr){2-4}\cmidrule(lr){5-7}\cmidrule(lr){8-10}
Learner & $\Delta$BIC & Deficit & F1 & $\Delta$BIC & Deficit & F1 & $\Delta$BIC & Deficit & F1\\
\midrule
\multicolumn{10}{l}{$n=12$}\\
generating structure & 0.00 & 3.17 & 1.00 & 0.00 & 0.82 & 1.00 & 0.00 & 0.16 & 1.00 \\
BN, BIC, $K=3$ & 14.7 & 7.40 & 0.55 & 52.8 & 1.53 & 0.71 & 88.2 & 0.23 & 0.84 \\
staged DAG, BIC, $K=2$ & 1.2 & 12.78 & 0.49 & 199.9 & 7.58 & 0.58 & 903.6 & 4.68 & 0.64 \\
staged DAG, BIC, $K=3$ & -81.7 & 14.37 & 0.47 & -74.3 & 2.76 & 0.61 & -39.1 & 0.42 & 0.69 \\
staged DAG, prior, $K=3$ & -35.2 & 7.21 & 0.66 & -41.1 & 1.60 & 0.76 & -21.5 & 0.21 & 0.90 \\
\midrule
\multicolumn{10}{l}{$n=16$}\\
generating structure & 0.00 & 4.02 & 1.00 & 0.00 & 1.07 & 1.00 & 0.00 & 0.19 & 1.00 \\
BN, BIC, $K=3$ & 35.9 & 9.21 & 0.68 & 73.4 & 2.31 & 0.75 & 126.4 & 0.35 & 0.84 \\
staged DAG, BIC, $K=2$ & 12.5 & 18.21 & 0.52 & 172.2 & 7.87 & 0.62 & 1104.5 & 6.04 & 0.65 \\
staged DAG, BIC, $K=3$ & -121.8 & 20.10 & 0.54 & -103.6 & 4.35 & 0.61 & -64.4 & 0.64 & 0.68 \\
staged DAG, prior, $K=3$ & -45.7 & 9.82 & 0.69 & -46.7 & 2.22 & 0.78 & -30.8 & 0.31 & 0.86 \\
\bottomrule
\end{tabular}
}
\end{table}

Tables~\ref{tab:s3} and~\ref{tab:s4} give the same results for $q=0$, where the generating model is a BN with parent sets of size at most three. The BN learner has the smallest held-out deficit in every cell. The existing staged tree learners and the uncapped learner under BIC have deficits seven to ten times that of the truth.

\begin{table}[h]
\centering\small
\caption{Simulation results at $n=8$ and $q=0$, averaged over twenty replicates. $\Delta$BIC is relative to the generating structure, the deficit is in nats per hundred test observations and F1 refers to the directed edges of the staged DAG.}
\label{tab:s3}
\resizebox{\textwidth}{!}{\begin{tabular}{lrrrrrrrrr}
\toprule
 & \multicolumn{3}{c}{$N=500$} & \multicolumn{3}{c}{$N=2000$} & \multicolumn{3}{c}{$N=10000$}\\
\cmidrule(lr){2-4}\cmidrule(lr){5-7}\cmidrule(lr){8-10}
Learner & $\Delta$BIC & Deficit & F1 & $\Delta$BIC & Deficit & F1 & $\Delta$BIC & Deficit & F1\\
\midrule
generating structure & 0.00 & 2.90 & 1.00 & 0.00 & 0.81 & 1.00 & 0.00 & 0.15 & 1.00 \\
BN, BIC, $K=3$ & -23.8 & 4.53 & 0.63 & -12.1 & 1.15 & 0.71 & -7.9 & 0.16 & 0.77 \\
staged DAG, BIC, $K=2$ & -33.1 & 7.70 & 0.62 & 116.4 & 5.61 & 0.62 & 717.1 & 4.14 & 0.63 \\
staged DAG, BIC, $K=3$ & -76.2 & 6.41 & 0.55 & -69.3 & 1.56 & 0.64 & -59.2 & 0.32 & 0.71 \\
staged DAG, BIC, no cap & -145.4 & 25.25 & 0.33 & -175.8 & 7.86 & 0.37 & -150.2 & 1.30 & 0.47 \\
staged DAG, prior, $K=3$ & -60.6 & 4.74 & 0.63 & -58.4 & 1.39 & 0.71 & -53.1 & 0.25 & 0.74 \\
staged DAG, prior, no cap & -60.6 & 4.74 & 0.63 & -58.4 & 1.39 & 0.71 & -53.1 & 0.25 & 0.74 \\
hill climbing, true order & -124.1 & 20.43 & 0.62 & -150.6 & 6.38 & 0.63 & -128.8 & 1.21 & 0.64 \\
greedy order search & -124.5 & 19.86 & 0.41 & -145.8 & 6.54 & 0.47 & -112.2 & 1.25 & 0.47 \\
exhaustive order search & -144.8 & 25.03 & 0.33 & -173.7 & 7.94 & 0.37 & -148.2 & 1.28 & 0.46 \\
\bottomrule
\end{tabular}
}
\end{table}

\begin{table}[h]
\centering\small
\caption{Results at $n=12$ and $n=16$ with $q=0$, means over twenty replicates, for learners that scale past eight variables.}
\label{tab:s4}
\resizebox{\textwidth}{!}{\begin{tabular}{lrrrrrrrrr}
\toprule
 & \multicolumn{3}{c}{$N=500$} & \multicolumn{3}{c}{$N=2000$} & \multicolumn{3}{c}{$N=10000$}\\
\cmidrule(lr){2-4}\cmidrule(lr){5-7}\cmidrule(lr){8-10}
Learner & $\Delta$BIC & Deficit & F1 & $\Delta$BIC & Deficit & F1 & $\Delta$BIC & Deficit & F1\\
\midrule
\multicolumn{10}{l}{$n=12$}\\
generating structure & 0.00 & 4.41 & 1.00 & 0.00 & 1.25 & 1.00 & 0.00 & 0.24 & 1.00 \\
BN, BIC, $K=3$ & -33.9 & 7.11 & 0.66 & -16.8 & 1.52 & 0.80 & -4.2 & 0.25 & 0.83 \\
staged DAG, BIC, $K=2$ & -51.3 & 12.14 & 0.58 & 267.3 & 11.41 & 0.68 & 1577.3 & 8.54 & 0.64 \\
staged DAG, BIC, $K=3$ & -127.4 & 14.14 & 0.53 & -124.6 & 3.10 & 0.66 & -83.6 & 0.43 & 0.76 \\
staged DAG, prior, $K=3$ & -82.8 & 8.56 & 0.64 & -99.6 & 2.31 & 0.79 & -73.3 & 0.33 & 0.85 \\
\midrule
\multicolumn{10}{l}{$n=16$}\\
generating structure & 0.00 & 6.14 & 1.00 & 0.00 & 1.74 & 1.00 & 0.00 & 0.33 & 1.00 \\
BN, BIC, $K=3$ & -47.6 & 10.24 & 0.72 & -18.4 & 2.10 & 0.82 & -5.9 & 0.34 & 0.87 \\
staged DAG, BIC, $K=2$ & -59.1 & 22.27 & 0.61 & 305.3 & 14.63 & 0.66 & 2264.1 & 12.70 & 0.73 \\
staged DAG, BIC, $K=3$ & -210.8 & 20.24 & 0.56 & -177.1 & 4.72 & 0.65 & -129.8 & 0.81 & 0.72 \\
staged DAG, prior, $K=3$ & -144.8 & 13.12 & 0.68 & -130.4 & 2.83 & 0.79 & -105.2 & 0.58 & 0.86 \\
\bottomrule
\end{tabular}
}
\end{table}

Table~\ref{tab:s5} reports the fraction of recovered skeleton edges whose direction agrees with the generating DAG. Both model classes contain structures that the data cannot tell apart, so the fraction is below one even when the skeleton is correct. Cell means rest on twenty replicates and have standard errors between $0.01$ and $0.05$, so the comparison is best read through the paired difference between the staged DAG learner with the prior and the BN learner. With $q=0.5$ it is $0.06$ over the $180$ replicates, with a standard error of $0.01$, and it decreases from $0.09$ at $N=500$ to $0.03$ at $N=10000$. On a second set of samples from the same generating models it is $0.03$, with a standard error of $0.01$. With $q=0$ it is $-0.01$, with a standard error of $0.01$. Permuting the columns of the data changes these fractions by at most $0.02$, so they do not depend on the order in which the variables are supplied.

\begin{table}[h]
\centering\small
\caption{Fraction of recovered skeleton edges oriented as in the generating DAG, averaged over twenty replicates, for the exact BN learner and the staged DAG learner under BIC and under the prior, all with $K=3$.}
\label{tab:s5}
\begin{tabular}{rrrrrrrr}
\toprule
 & & \multicolumn{3}{c}{$q=0.5$} & \multicolumn{3}{c}{$q=0$} \\
\cmidrule(lr){3-5}\cmidrule(lr){6-8}
$n$ & $N$ & BN & BIC & prior & BN & BIC & prior \\
\midrule
8 & 500 & 0.61 & 0.74 & 0.76 & 0.72 & 0.66 & 0.72 \\
 & 2,000 & 0.74 & 0.83 & 0.81 & 0.77 & 0.75 & 0.76 \\
 & 10,000 & 0.84 & 0.89 & 0.87 & 0.79 & 0.81 & 0.77 \\
12 & 500 & 0.69 & 0.76 & 0.81 & 0.76 & 0.71 & 0.75 \\
 & 2,000 & 0.79 & 0.80 & 0.85 & 0.85 & 0.80 & 0.84 \\
 & 10,000 & 0.87 & 0.90 & 0.92 & 0.84 & 0.85 & 0.86 \\
16 & 500 & 0.82 & 0.82 & 0.84 & 0.84 & 0.77 & 0.81 \\
 & 2,000 & 0.85 & 0.87 & 0.88 & 0.87 & 0.81 & 0.84 \\
 & 10,000 & 0.88 & 0.89 & 0.90 & 0.88 & 0.85 & 0.87 \\
\bottomrule
\end{tabular}

\end{table}

Table~\ref{tab:s6} repeats the comparison at $n=12$ with two or three levels per variable, chosen at random. A parent set of size three then has up to $27$ configurations. Beyond twelve observed ones a binary variable is handled by the dynamic programme and any other by greedy merging. With $q=0.5$ the penalized learner has a smaller deficit than the BN, $3.34$ against $3.93$ at $N=2000$, and a higher F1, $0.90$ against $0.79$. With $q=0$ the BN is ahead, $3.17$ against $5.18$. The positive $\Delta$BIC of the BN learner at $q=0.5$, $249$ and $365$, shows that with full tables it cannot reach the score of the generating structure.

\begin{table}[h]
\centering\small
\caption{Simulation results at $n=12$ with two or three levels per variable, averaged over twenty replicates.}
\label{tab:s6}
\resizebox{\textwidth}{!}{\begin{tabular}{lrrrrrrrrrrrr}
\toprule
 & \multicolumn{6}{c}{$q=0$} & \multicolumn{6}{c}{$q=0.5$}\\
\cmidrule(lr){2-7}\cmidrule(lr){8-13}
 & \multicolumn{3}{c}{$N=2000$} & \multicolumn{3}{c}{$N=10000$} & \multicolumn{3}{c}{$N=2000$} & \multicolumn{3}{c}{$N=10000$}\\
\cmidrule(lr){2-4}\cmidrule(lr){5-7}\cmidrule(lr){8-10}\cmidrule(lr){11-13}
Learner & $\Delta$BIC & Deficit & F1 & $\Delta$BIC & Deficit & F1 & $\Delta$BIC & Deficit & F1 & $\Delta$BIC & Deficit & F1\\
\midrule
generating structure & 0.00 & 2.80 & 1.00 & 0.00 & 0.69 & 1.00 & 0.00 & 1.68 & 1.00 & 0.00 & 0.34 & 1.00 \\
BN, BIC, $K=3$ & -13.3 & 3.17 & 0.85 & -1.7 & 0.73 & 0.84 & 249.1 & 3.93 & 0.79 & 365.4 & 0.63 & 0.85 \\
staged DAG, BIC, $K=2$ & 184.3 & 18.17 & 0.70 & 3028.1 & 18.09 & 0.69 & 381.6 & 16.17 & 0.68 & 2090.3 & 11.58 & 0.69 \\
staged DAG, BIC, $K=3$ & -397.0 & 8.40 & 0.64 & -410.3 & 1.62 & 0.72 & -188.1 & 6.52 & 0.64 & -123.4 & 1.13 & 0.69 \\
staged DAG, prior, $K=3$ & -322.3 & 5.18 & 0.85 & -368.4 & 1.27 & 0.85 & -120.1 & 3.34 & 0.90 & -76.0 & 0.59 & 0.94 \\
\bottomrule
\end{tabular}
}
\end{table}

Table~\ref{tab:s7} varies the cap $K$ from one to five at $n=12$, $N=2000$ and $q=0.5$. Under BIC the selected model changes with every increase of $K$, and the deficit first falls, then grows, as larger parent sets expose larger partition spaces to the optimizer. Under the penalized score the model selected with $K=3$ is also selected with $K=4$ and $K=5$ in all twenty replicates, with $1.15$ parents per variable on average and a deficit of $1.33$. The generating parent sets have at most three variables.

\begin{table}[h]
\centering\small
\caption{Sensitivity to the cap $K$ at $n=12$, $N=2000$ and $q=0.5$, over twenty replicates. Every local problem is solved exactly. Mean $|S_i|$ is the average size of the selected parent sets, and the last column the percentage of replicates in which the selected model coincides with the one selected at $K=5$.}
\label{tab:s7}
\begin{tabular}{llrrrrr}
\toprule
Score & $K$ & Parent sets & Mean $|S_i|$ & Deficit & F1 & Same as $K=5$ (\%)\\
\midrule
BIC & 1 & 144 & 0.73 & 24.91 & 0.42 & 0 \\
BIC & 2 & 804 & 1.39 & 6.49 & 0.61 & 0 \\
BIC & 3 & 2784 & 2.17 & 2.43 & 0.60 & 0 \\
BIC & 4 & 6744 & 2.89 & 4.79 & 0.49 & 0 \\
BIC & 5 & 12288 & 3.47 & 8.31 & 0.42 & 100 \\
\midrule
BIC + prior & 1 & 144 & 0.70 & 25.02 & 0.40 & 5 \\
BIC + prior & 2 & 804 & 1.09 & 6.35 & 0.62 & 10 \\
BIC + prior & 3 & 2784 & 1.15 & 1.33 & 0.76 & 100 \\
BIC + prior & 4 & 6744 & 1.15 & 1.33 & 0.76 & 100 \\
BIC + prior & 5 & 12288 & 1.15 & 1.33 & 0.76 & 100 \\
\bottomrule
\end{tabular}

\end{table}

Table~\ref{tab:s8} varies the exactness threshold at $n=12$, $N=2000$, $q=0.5$ and $K=3$ under the penalized score. The dynamic programme for binary variables is switched off in these runs, so that the threshold separates the exact search from greedy merging, the fallback for variables with more than two values. Every parent set has at most eight configurations, so the local scores are all exact from $m_{\max}=8$ on. With $m_{\max}=0$ every local problem is solved by greedy merging.

\begin{table}[h]
\centering\small
\caption{Sensitivity to the exactness threshold $m_{\max}$ at $n=12$, $N=2000$, $q=0.5$ and $K=3$ under the penalized score, over twenty replicates, with the dynamic programme for binary variables switched off. Exact is the percentage of local problems solved by the branch and bound, and the last column the percentage of replicates in which the selected model coincides with the one selected at $m_{\max}=14$.}
\label{tab:s8}
\begin{tabular}{rrrrrr}
\toprule
$m_{\max}$ & Exact (\%) & Time (s) & Deficit & F1 & Same as $m_{\max}=14$ (\%)\\
\midrule
0 & 0 & 0.05 & 1.31 & 0.76 & 80 \\
6 & 30 & 0.05 & 1.31 & 0.76 & 80 \\
8 & 100 & 0.05 & 1.33 & 0.76 & 100 \\
10 & 100 & 0.06 & 1.33 & 0.76 & 100 \\
12 & 100 & 0.06 & 1.33 & 0.76 & 100 \\
14 & 100 & 0.05 & 1.33 & 0.76 & 100 \\
\bottomrule
\end{tabular}

\end{table}

\begin{figure}[h]
\centering
\includegraphics[width=0.8\textwidth]{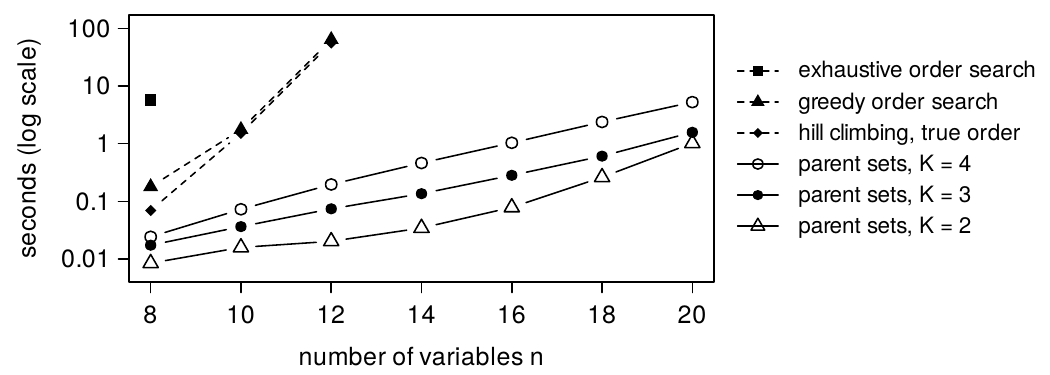}
\caption{Median computing time in seconds, on a log scale, against the number of variables, for $5000$ observations with $q=0.5$. Dashed lines are the existing learners and solid lines the parent-set learner with the penalized score.}
\label{fig:s1}
\end{figure}

Figure~\ref{fig:s1} gives the median time over three data sets of $5000$ observations with $q=0.5$ as $n$ grows from $8$ to $20$, on a single core. Hill climbing with a known order and the greedy order search take about a minute at $n=12$, more than thirty-five times their cost at $n=10$. The existing learners were not run at larger sizes. They are run with the development version 2.3.0.9999 of the stagedtrees package, which merges stages in compiled code. With the release 2.3.0 on CRAN they are slower by about two orders of magnitude.

\section{Networks from the literature}\label{sec:lit}

Table~\ref{tab:s9} reads the conditional probability tables of the $202$ discrete networks in the bnRep repository as staged DAGs. A table of $X_i$ given a parent set $S$ is a vertex of a staged DAG whose partition groups the configurations in $\cX_S$ with the same row. Two rows of an elicited table coincide when the authors assigned the same distribution to two configurations, and approximately when the assigned values differ by rounding. Rows within total variation distance $\tau$ are grouped with complete linkage. The parent set is then reduced to the variables the partition is sensitive to, and the edges are classified as in Section~\ref{sec:inference}.

\begin{table}[h]
\centering\small
\caption{Conditional probability tables of the $202$ discrete networks in the bnRep repository read as staged DAGs, for three tolerances $\tau$ on the total variation distance between rows. Networks counts those with at least one asymmetric edge, the four label columns are shares of the edges, Parameters is the number of free parameters of the stagings as a share of that of full tables, and the last column is the share of vertices with at least two parent configurations in the same stage, among the vertices with parents.}
\label{tab:s9}
\resizebox{\textwidth}{!}{\begin{tabular}{lrrrrrrrr}
\toprule
$\tau$ & Networks & Edges & Symmetric & Context & Partial & Local & Parameters & Vertices merged \\
\midrule
$0$ & 148 of 202 & 4500 & 48.6\% & 36.1\% & 7.8\% & 7.6\% & 37.9\% & 40.9\% \\
$0.01$ & 162 of 202 & 4481 & 38.4\% & 40.1\% & 11.4\% & 10.2\% & 33.9\% & 49.2\% \\
$0.05$ & 175 of 202 & 4422 & 28.6\% & 46.2\% & 15.3\% & 9.9\% & 26.7\% & 60.1\% \\
\bottomrule
\end{tabular}
}
\end{table}

Half of the $4514$ edges carry an asymmetric independence when rows are required to coincide exactly. The share rises to $62\%$ at a tolerance of $0.01$ and to $71\%$ at $0.05$. Context-specific independence is the most common form, and the stagings have $38\%$ of the parameters of full tables. Coinciding rows are rare for vertices with one parent and the norm beyond that. At least two configurations share a stage in $58\%$ of the vertices with two parents, $71\%$ of those with three and $86\%$ of those with four. A declared parent that the table ignores altogether is rare, $14$ edges of $4514$.

Table~\ref{tab:s10} splits the audit with $\tau=0$ by the way the original authors obtained the probabilities, as recorded in bnRep, and reports the networks from medicine separately. In the $30$ networks whose probabilities were elicited from experts, $67\%$ of the edges are asymmetric and the stagings need $10\%$ of the parameters of full tables. In the $102$ networks whose probabilities were estimated from data the figures are $37\%$ and $66\%$. In the $20$ networks from medicine they are $40\%$ and $70\%$. In about half of the vertices with coinciding rows these rows are all deterministic, as in the logic gates of reliability models. In $6\%$ they are all uniform, which in tables estimated from data usually marks configurations never observed.

\begin{table}[h]
\centering\small
\caption{Audit of the conditional probability tables with $\tau=0$ by source of the probabilities. Asymmetric edges is the share of edges with a context-specific, partial or local independence, Parameters the number of free parameters of the stagings as a share of that of full tables, and Vertices merged the share of vertices with at least two parent configurations in the same stage, among the vertices with parents.}
\label{tab:s10}
\begin{tabular}{lrrrrr}
\toprule
Source of the probabilities & Networks & Edges & Asymmetric edges & Parameters & Vertices merged \\
\midrule
Elicited from experts & 30 & 981 & 67.2\% & 10.3\% & 60.6\% \\
Mixed & 25 & 1026 & 64.4\% & 23.8\% & 57.1\% \\
Domain knowledge & 35 & 585 & 51.6\% & 47.2\% & 37.5\% \\
Estimated from data & 102 & 1858 & 36.7\% & 65.9\% & 27.8\% \\
Synthetic & 10 & 50 & 24.0\% & 90.9\% & 16.7\% \\
\midrule
Medicine (all sources) & 20 & 488 & 40.0\% & 70.4\% & 41.6\% \\
All networks & 202 & 4500 & 51.4\% & 37.9\% & 40.9\% \\
\bottomrule
\end{tabular}

\end{table}

Table~\ref{tab:s11} uses the $115$ discrete networks with $5$ to $20$ variables, at most twelve levels per variable and complete tables as generating models, with samples of $N\in\{500,2000,10000\}$. The exact BN learner is compared with the staged DAG learner with and without the prior. All three use $K=3$ and $m_{\max}=10$. The truth is the staged DAG read from the tables with $\tau=0$. The networks have a median of $9$ variables and $12$ edges, with in-degrees up to nine. At $\tau=0$ they have $13.2$ edges on average, of which $5.7$ are asymmetric. Each quantity is averaged over three replicates and then over networks, so that networks weigh equally.

With the prior the staged DAG learner recovers the skeleton as well as the BN learner at every sample size, with an F1 of $0.73$ against $0.71$ at $N=500$ and $0.88$ for both at $N=10000$. It orients the skeleton better at small samples, with $0.71$ against $0.66$ of the recovered edges in the true direction at $N=500$ and $0.74$ for both at $N=10000$. The gain comes from the asymmetric edges, of which it orients $79\%$ correctly against $69\%$ at $N=500$, while on the symmetric edges the two learners are level. Its held-out deficit is lower on average, $16.7$ against $20.1$ nats per hundred observations at $N=500$ and $3.8$ against $4.1$ at $N=10000$, although it is the lower of the two in only about half of the networks. The learner without the prior overfits, with about $20$ edges per network against $13$ in the truth. The prior is conservative at small samples. At $N=500$ the selected models have $58\%$ of the parameters of the truth, because rows that differ by small amounts are kept in one stage until the data separate them. On the $81$ networks whose in-degrees are at most three, where the cap does not bind, the staged DAG learner with the prior reaches a skeleton F1 of $0.91$ and a deficit of $0.76$ at $N=10000$, against $0.90$ and $1.22$ for the BN learner. Against the truth read with $\tau=0.01$, the adjusted Rand index at $N=10000$ is $0.75$ for the staged DAG and $0.61$ for the BN. With rows required to coincide exactly the two indices are level at that sample size, and the BN has the higher one at the smaller sizes (Table~\ref{tab:s11}).

\begin{table}[h]
\centering\small
\caption{Recovery of the staged DAGs implied by the $115$ generating networks. Oriented is the fraction of recovered skeleton edges with the true direction, Parent sets the fraction of vertices whose relevant parent set is recovered exactly, ARI the adjusted Rand index of the partitions on those vertices, Parameters the ratio to the number of parameters of the truth and Deficit the held-out deficit in nats per hundred observations.}
\label{tab:s11}
\resizebox{\textwidth}{!}{\begin{tabular}{rlrrrrrrr}
\toprule
$N$ & Learner & Skeleton F1 & Oriented & Edge F1 & Parent sets & ARI & Parameters & Deficit \\
\midrule
500 & BN, $K=3$ & 0.71 & 0.66 & 0.49 & 0.43 & 0.75 & 0.78 & 20.14 \\
 & staged DAG, BIC, $K=3$ & 0.58 & 0.63 & 0.37 & 0.20 & 0.62 & 0.70 & 57.19 \\
 & staged DAG, prior, $K=3$ & 0.73 & 0.71 & 0.53 & 0.47 & 0.57 & 0.58 & 16.69 \\
\addlinespace
2,000 & BN, $K=3$ & 0.81 & 0.70 & 0.59 & 0.50 & 0.73 & 0.93 & 9.21 \\
 & staged DAG, BIC, $K=3$ & 0.64 & 0.67 & 0.44 & 0.25 & 0.65 & 0.75 & 14.78 \\
 & staged DAG, prior, $K=3$ & 0.82 & 0.73 & 0.62 & 0.53 & 0.61 & 0.67 & 7.19 \\
\addlinespace
10,000 & BN, $K=3$ & 0.88 & 0.74 & 0.67 & 0.55 & 0.70 & 1.11 & 4.14 \\
 & staged DAG, BIC, $K=3$ & 0.69 & 0.71 & 0.50 & 0.31 & 0.72 & 0.83 & 4.79 \\
 & staged DAG, prior, $K=3$ & 0.88 & 0.74 & 0.68 & 0.58 & 0.71 & 0.78 & 3.79 \\
\bottomrule
\end{tabular}
}
\end{table}

\section{Stroke trial application}\label{sec:stroke}

Table~\ref{tab:s12} reports the staged DAG selected under the penalized score for several values of the cap $K$ and of the exactness threshold $m_{\max}$, with the tiers of Section~\ref{sec:application}. It also gives the number of parents that the two randomized treatments receive with the prior and under BIC alone. The model of the main text is the one in the fifth row. It is unchanged for $K=5$ and for $m_{\max}$ equal to $12$ or $20$. With $m_{\max}=24$ the graph and the number of stages of every variable are the same, and the score is $0.2$ higher because a partition solved greedily at the lower thresholds is solved exactly. With $K\leq 3$ the cap binds and the graph has fewer edges. The treatments have no parents with the prior at any setting. Under BIC alone they receive four parents in all with $K=2$, six with $K=3$, eight with $K=4$ and ten with $K=5$.

\begin{table}[h]
\centering\small
\caption{Stability of the staged DAG learned from the stroke trial. Exact is the percentage of candidate local problems solved exactly, and Treatment parents the total number of parents of aspirin and heparin.}
\label{tab:s12}
\resizebox{\textwidth}{!}{\begin{tabular}{rrrrrrrrr}
\toprule
 & & \multicolumn{5}{c}{With the prior} & \multicolumn{2}{c}{BIC alone}\\
\cmidrule(lr){3-7}\cmidrule(lr){8-9}
$K$ & $m_{\max}$ & Penalized score & Edges & Parameters & Exact (\%) & Treatment parents & Edges & Treatment parents\\
\midrule
1 & 18 & -192935.20 & 12 & 49 & 100 & 0 & 13 & 0 \\
2 & 18 & -191501.26 & 24 & 82 & 100 & 0 & 29 & 4 \\
3 & 18 & -190694.32 & 30 & 91 & 96 & 0 & 42 & 6 \\
4 & 12 & -190397.19 & 32 & 104 & 78 & 0 & 53 & 8 \\
4 & 18 & -190397.19 & 32 & 104 & 82 & 0 & 53 & 8 \\
4 & 20 & -190397.19 & 32 & 104 & 83 & 0 & 53 & 8 \\
4 & 24 & -190396.96 & 32 & 104 & 88 & 0 & 53 & 8 \\
5 & 18 & -190397.19 & 32 & 104 & 75 & 0 & 62 & 10 \\
\bottomrule
\end{tabular}
}
\end{table}

Table~\ref{tab:s13} lists the ten edges of the staged DAG whose endpoints lie in the same tier. All of them join variables measured at randomization. For each edge the learned model is compared with the best staged DAG that contains the reversed edge, under the same tiers and prior. The difference in penalized score is the log posterior odds of the learned orientation, and both differences are positive when the learned direction is preferred. The last two columns give the context interventional discrepancy (CID) between the two models in both directions, which sums over the variables the fraction of contexts in which the interventional distribution inferred under one model would be wrong under the other. The orientations between sex and age and between blood pressure and consciousness are close to arbitrary, with log odds below one. The three edges into the delay from onset are the firmest.

\begin{table}[h]
\centering\small
\caption{Orientation of the edges whose endpoints lie in the same tier. The first two columns compare the learned staged DAG with the best one that contains the reversed edge, through the difference in penalized score and the difference in BIC. The next two give the numbers of free parameters of the two models, and the last two the CID in both directions. AF is atrial fibrillation, SBP systolic blood pressure and CT computed tomography before randomization.}
\label{tab:s13}
\resizebox{\textwidth}{!}{\begin{tabular}{lrrrrrr}
\toprule
Edge & $\Delta$ penalized score & $\Delta$BIC & Parameters & Parameters, reversed & CID & CID, reversed\\
\midrule
Sex $\to$ Age & 0.9 & 0.0 & 104 & 104 & 1.00 & 1.00 \\
Conscious $\to$ AF & 8.8 & 20.7 & 104 & 109 & 2.67 & 3.00 \\
SBP $\to$ Conscious & 0.3 & 24.6 & 104 & 108 & 1.50 & 2.00 \\
AF $\to$ Syndrome & 14.8 & -7.5 & 104 & 103 & 1.50 & 1.50 \\
Conscious $\to$ Syndrome & 27.5 & 22.1 & 104 & 109 & 3.67 & 4.00 \\
Conscious $\to$ Delay & 64.1 & 119.6 & 104 & 105 & 5.17 & 6.00 \\
Syndrome $\to$ Delay & 76.7 & 187.3 & 104 & 102 & 3.17 & 3.33 \\
CT $\to$ Delay & 77.9 & 223.9 & 104 & 100 & 2.00 & 2.00 \\
Conscious $\to$ CT & 18.0 & 0.8 & 104 & 109 & 4.17 & 5.00 \\
Syndrome $\to$ CT & 16.1 & 8.3 & 104 & 108 & 2.50 & 3.00 \\
\bottomrule
\end{tabular}
}
\end{table}
\section{An alternative prior over partitions}\label{sec:altprior}

The alternative prior of Section~\ref{sec:prior}, due to Pensar, Kohonen and Corander, is uniform over the number of blocks and then over the partitions with that number. Let a parent set of $X_i$ have $m$ observed configurations, and write $\stirling{m}{b}$ for the Stirling number of the second kind, the number of partitions of $m$ objects into $b$ blocks. For a partition with $b$ blocks the term $\log\Bell(m)$ of \eqref{eq:pen-score} becomes
\begin{equation}\label{eq:altprior}
\log m+\log\stirling{m}{b}.
\end{equation}
A single block and a full table are both charged $\log m$, and the charge is largest for intermediate $b$. The term depends on the partition through $b$, so it enters the local search. In the exact search, with $c_1,\dots,c_t$ assigned to $b$ blocks $B_1,\dots,B_b$, every completion has between $b$ and $b+m-t$ blocks and value at most
\begin{equation}\label{eq:altbound}
\sum_{j=1}^{b}h(N_i(B_j,\cdot))+\sum_{t'=t+1}^{m}h(N_i(c_{t'},\cdot))-\min_{b\leq b'\leq b+m-t}\Big\{\frac{\log N}{2}\,b'(k_i-1)+\log\stirling{m}{b'}\Big\},
\end{equation}
which takes the place of \eqref{eq:bound}. The greedy search follows the merging path down to one block and keeps the best partition on it. For a binary variable beyond the threshold, the recursion \eqref{eq:binary-dp} is run with the number of blocks as a second index. It gives the best partition into runs with exactly $b$ blocks for every $b$, which is the best partition with $b$ blocks by the last part of the proof of Proposition~\ref{prop:binary}, and the value of $b$ with the best score is kept. The parent-set term of the prior and the dynamic programme are unchanged. Pensar, Kohonen and Corander pair their prior with a marginal likelihood. BIC is kept here, so that the two learners differ in the prior over partitions only.

Table~\ref{tab:s14} compares the two priors in the design of Table~\ref{tab:sim}, with the same generating models and new samples. The two learners select models of similar quality. The paired difference in deficit, alternative minus present, lies between $-0.14$ and $0.03$ over the six settings, with standard errors from $0.04$ to $0.08$. The largest gain of the alternative, $0.14$ with standard error $0.05$, is on data from a BN with twelve variables, where the tables are full and \eqref{eq:altprior} charges them $\log m$ instead of $\log\Bell(m)$.

On the stroke trial the alternative prior returns $33$ edges and $99$ parameters, against $32$ and $104$. The two graphs share $31$ edges. They differ in the orientation of the edge between blood pressure and consciousness, which has log posterior odds below one in Table~\ref{tab:s13}, and in an added edge from the stroke syndrome to blood pressure. Neither treatment has parents, and every variable recorded after randomization has the same parents under the two priors. On the folds of Section~\ref{sec:application} the cross-validated log-likelihood of the alternative is lower by $0.002$ nats per patient, with standard error $0.001$.

\begin{table}[h]
\centering\small
\caption{The prior of the paper and the alternative prior \eqref{eq:altprior} at $N=2000$, with the columns of Table~\ref{tab:sim}. Means over $20$ replicates.}
\label{tab:s14}
\resizebox{\textwidth}{!}{\begin{tabular}{lrrrrrrrrr}
\toprule
 & \multicolumn{3}{c}{$n=8$} & \multicolumn{3}{c}{$n=12$} & \multicolumn{3}{c}{$n=16$}\\
\cmidrule(lr){2-4}\cmidrule(lr){5-7}\cmidrule(lr){8-10}
Learner & $\Delta$BIC & Deficit & F1 & $\Delta$BIC & Deficit & F1 & $\Delta$BIC & Deficit & F1\\
\midrule
\multicolumn{10}{l}{\textit{Context-specific structure, $q=0.5$}}\\
generating structure & 0.0 & 0.51 & 1.00 & 0.0 & 0.72 & 1.00 & 0.0 & 1.04 & 1.00 \\
BN, BIC, $K=3$ & 25.5 & 1.02 & 0.61 & 51.5 & 1.50 & 0.73 & 71.3 & 2.25 & 0.73 \\
staged DAG, prior of the paper, $K=3$ & -22.0 & 0.94 & 0.65 & -43.1 & 1.42 & 0.77 & -43.7 & 2.28 & 0.76 \\
staged DAG, alternative prior, $K=3$ & -20.3 & 0.90 & 0.66 & -42.4 & 1.45 & 0.75 & -44.9 & 2.31 & 0.77 \\
\midrule
\multicolumn{10}{l}{\textit{BN, $q=0$}}\\
generating structure & 0.0 & 0.78 & 1.00 & 0.0 & 1.16 & 1.00 & 0.0 & 1.69 & 1.00 \\
BN, BIC, $K=3$ & -12.3 & 1.10 & 0.70 & -16.7 & 1.39 & 0.79 & -19.0 & 2.34 & 0.82 \\
staged DAG, prior of the paper, $K=3$ & -59.8 & 1.33 & 0.70 & -102.5 & 2.09 & 0.80 & -133.5 & 2.91 & 0.81 \\
staged DAG, alternative prior, $K=3$ & -56.2 & 1.35 & 0.71 & -98.3 & 1.95 & 0.79 & -128.8 & 2.81 & 0.80 \\
\bottomrule
\end{tabular}
}
\end{table}
\end{document}